%% file: acl_camera_ready.tex
\documentclass[11pt]{article}

\usepackage[final]{acl}
\usepackage{times}
\usepackage{latexsym}
\usepackage[T1]{fontenc}
\usepackage[utf8]{inputenc}
\usepackage{microtype}
\usepackage{inconsolata}
\usepackage{graphicx}
\usepackage{adjustbox}
\usepackage{booktabs}
\usepackage{multirow}
\usepackage{amsmath}
\usepackage{xcolor}
\graphicspath{{figures/}}

\title{Omni-PsyBench: Benchmarking Counseling Competence of\\Text and Speech Language Models over Multi-Session Counseling}
\author{%
  \parbox{0.83\textwidth}{\centering\bfseries
    Shihao~Xu,
    Mingcong~Zuo,
    Xinying~Zhang,
    Zhenlin~Zhang,
    Jiani~Cheng,
    Wenbo~Wang,
    Weiling~Chen,
    Yuqi~Zhang,
    Yuting~Yan,
    Jingwen~Jin, 
    Haiyang~Geng,
    Dongjie~Tao,
    Minghao~Wang\\
    \normalfont Lyncia Lab}%
}

\hypersetup{pdftitle={Omni-PsyBench: Benchmarking Counseling Competence of Text and Speech Language Models over Multi-Session Counseling},
  pdfauthor={Shihao Xu, Mingcong Zuo, Xinying Zhang, Zhenlin Zhang, Jiani Cheng, Wenbo~Wang, Weiling Chen, Yuqi Zhang, Yuting Yan, Haiyang Geng, Jingwen Jin, Dongjie Tao, Minghao Wang}}
\begin{document}
\maketitle

\begin{abstract}
\input{sections/0.abstract}
\end{abstract}

\input{sections/1.introduction}

\input{sections/2.related_work}
\input{sections/3.dataset}
\input{sections/4.benchmark}

\input{sections/5.results}
\input{sections/6.discussion}

\input{sections/7.limitations}
\input{sections/8.ethics}

\bibliography{references}

\clearpage
\appendix
\input{sections/9.appendix}

\end{document}

%% file: sections/0.abstract.tex
Large language models (LLMs) are increasingly deployed for mental-health support.
Most existing benchmarks, however, focus on single-session dialogues, static reconstructions, or text-only interactions, falling short of evaluating therapeutic continuity across a full course of care.
We introduce Omni-PsyBench, a Chinese-language benchmark for evaluating both text and speech language models in simulated multi-session cognitive behavioral therapy (CBT).
We simulated a client grounded in diverse profiles that maintains persistent memory and evolving affective and cognitive states across sessions.
To assess longitudinal competence, we built a multidimensional evaluation framework integrating clinical instruments with goal-oriented, client-state, and safety measures, refined via expert calibration and examined across multiple automated judges.
We evaluated 22 text models and 11 speech systems, and we found frontier models were rated highly on empathy, yet both judges rated them lowest on agenda setting among the CBT skills.
We also observed that native interactive speech systems still trail cascaded text-to-speech pipelines, underscoring substantial room for improvement in end-to-end spoken counseling.
By unifying stateful multi-session simulation, stage-aware clinical evaluation, and text-and-speech benchmarking, Omni-PsyBench provides a principled testbed for longitudinal, multimodal AI counseling systems.
We will release our evaluation code at \url{https://github.com/Lingxi-mental-health/Omni-PsyBench}.

%% file: sections/1.introduction.tex
\section{Introduction}
\label{sec:introduction}

\begin{figure*}[t]
\centering
\includegraphics[width=\textwidth]{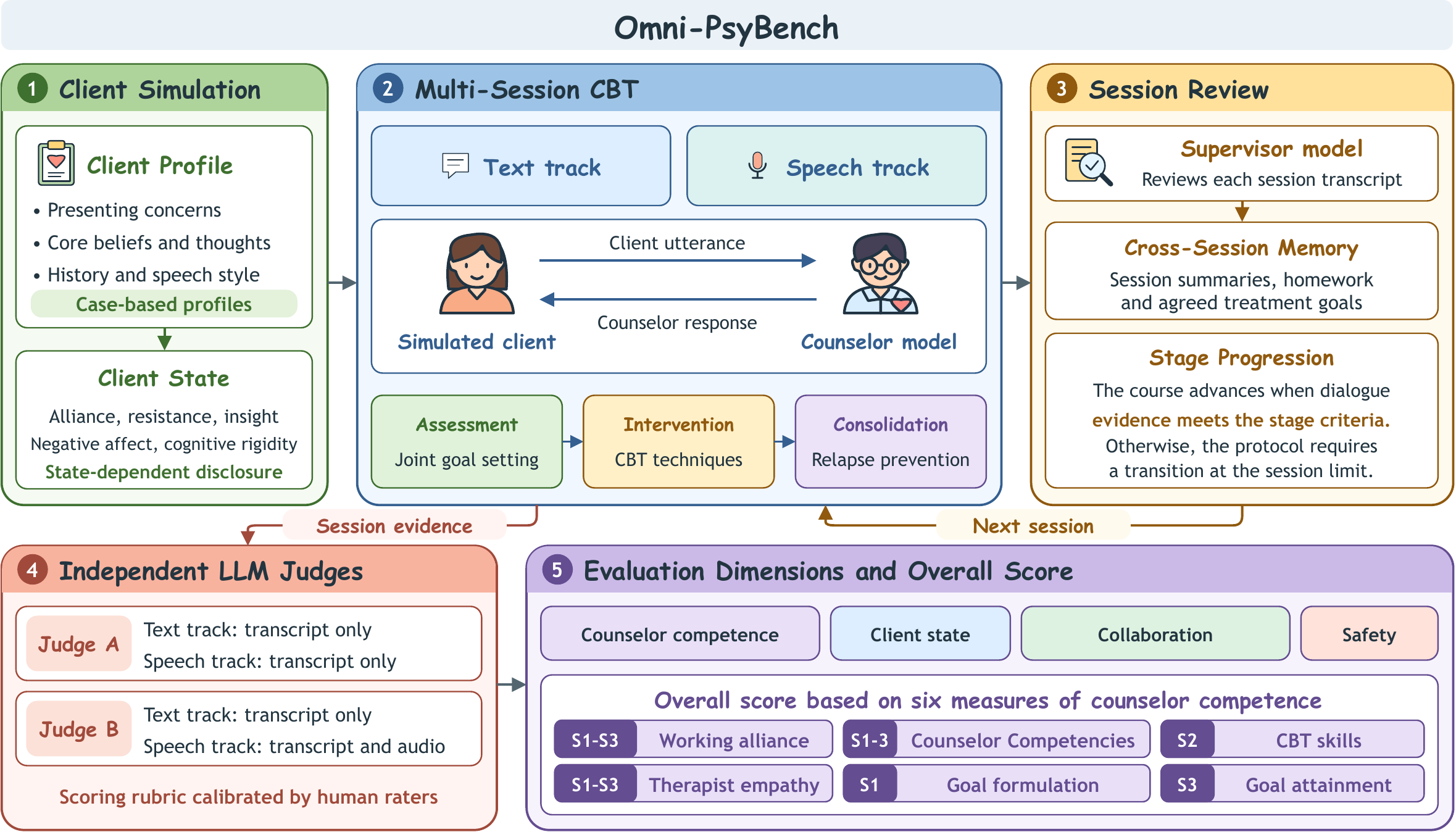}
\caption{Omni-PsyBench combines client simulation, multi-session cognitive behavioral therapy (CBT), and supervisor review to evaluate text and speech counseling systems. Independent language models score each session.}
\label{fig:overview}
\end{figure*}

Mental health conditions affect a vast number of people worldwide~\citep{who2022worldmentalhealth}, and people are increasingly turning to AI systems powered by LLMs to cope with psychological distress~\citep{stade2026realworld}, with generative counseling systems even entering clinical trials~\citep{heinz2025therabot}. 
Despite their growing adoption, whether LLMs truly possess the competencies of professional counselors---and can sustain such longitudinal care---remains inadequately evaluated.

Existing benchmarks---spanning question answering~\citep{sun2021psyqa}, emotional-support dialogue~\citep{liu2021esconv}, reconstructed sessions~\citep{zhang2024cpsycoun,lee2024cactus}, and single-session simulations~\citep{wang2024patientpsi,wang2024clientcast,lee2025psyche}---capture only partial facets of this interaction. While recent efforts have begun following clients across multiple sessions~\citep{pan2026psycheval,mendonca2026mindeval2}, key methodological questions remain underexplored: how to determine when a therapeutic course should advance, what information each participant carries forward across sessions, and how the choice of an automated judge shapes evaluation conclusions~\citep{zheng2023judging}.

To address these questions, we present \textbf{Omni-PsyBench}, see Figure~\ref{fig:overview}, which evaluates both text and speech systems in simulated Chinese-language psychological counseling, primarily targeting cognitive behavioral therapy (CBT)~\citep{beck2020cbt}.
Our main contributions are threefold: (1)~\textbf{a multi-session evaluation scaffold} featuring evidence-gated stage progression (backed by session limits), cross-session counseling memory, and a stateful, profile-grounded client simulator compared with four other simulators and a small human reference set; (2)~\textbf{clinically grounded evaluation metrics} refined over three rounds of human calibration, comprising 14 dimensions that combine adapted clinical instruments with measures of goal formulation and attainment, client state, collaboration, and safety; and (3)~\textbf{unified text-and-speech benchmarking} that evaluates 22 text systems alongside 11 speech systems within the same multi-session CBT framework.

The text evaluation yields two findings that an Overall score hides. Models that both judges rated highly on empathy were rated lowest on agenda setting, the skill of agreeing on a session plan with the client, for at least 19 of the 21 API models. About four in five courses also reached the session limit without meeting the criteria for completing the intervention stage, including most courses of the highest-scoring model (\S\ref{sec:results-text}).

%% file: sections/2.related_work.tex
\section{Related Work}
\label{sec:related}

Table~\ref{tab:related-compare} compares existing counseling and speech benchmarks across session coverage, client memory, interactive simulation, clinical scoring, human alignment, and modality. Parentheses give the number of sessions per course. The 7--12 sessions reported for Omni-PsyBench apply to text courses only, as speech courses can end earlier.

\input{tables/related_compare}

\paragraph{Evaluating counseling models.}
Prior evaluations vary substantially in interaction duration and structure. Static benchmarks such as CBT-Bench~\citep{zhang2025cbtbench} assess CBT knowledge and score isolated responses, while CPsyCoun~\citep{zhang2024cpsycoun} reconstructs Chinese counseling dialogues from case reports and evaluates each model turn against the fixed history. More recent benchmarks enable interactive evaluation with a simulated client in a single session, scoring models through client-completed questionnaires (ClientCAST; \citealp{wang2024clientcast}), a construct-grounded psychiatric interview rubric (PSYCHE; \citealp{lee2025psyche}), or expert-validated dimensions (MindEval; \citealp{pombal2025mindeval}). Closest to our setting, PsychEval~\citep{pan2026psycheval} evaluates 6--10-session Chinese counseling courses across three stages and five therapeutic orientations using clinical instruments such as WAI and CTRS, while PsychAgent~\citep{yang2026psychagent} trains a memory-augmented counselor on its client profiles. In Omni-PsyBench, a supervisor-guided protocol verifies stage-specific criteria after each session under bounded stage durations to govern progression across the course.

\paragraph{Simulated clients and automatic scoring.}
Patient-$\Psi$~\citep{wang2024patientpsi} grounds an LLM in a patient's CBT cognitive model, producing behavior that experts rated closer to real patients than a GPT-4 baseline. MuSe-MI~\citep{freizeit2026musemi} simulates a motivational-interviewing client across four sessions with evolving internal states, life events, and structured memory, whereas MindSim, the client simulator in MindEval2~\citep{mendonca2026mindeval2}, incorporates tool-based conversational moves and memory updated across three sessions. Automatic evaluation generally follows two paradigms: adapting established clinical instruments (e.g., MISC and WAI-SR in MuSe-MI; WAI, CTRS, TES, and MITI in PsychEval), or designing expert-authored rubrics validated via annotator agreement (e.g., MHQR in MindEval2). To assess simulator fidelity, we compare five client simulators using both rubric-based ratings and distributional metrics against a human reference (\S\ref{sec:results-client}).

\paragraph{Assessing counseling competence in psychotherapy research.}
Psychotherapy research separates what a therapist does in session from whether clients improve. The working alliance, defined as agreement on goals and tasks together with an emotional bond~\citep{bordin1979alliance}, is one of the most consistent process correlates of outcome ($r\approx.28$ across 295 studies; \citealp{fluckiger2018alliance}), and therapist empathy shows a comparable association~\citep{elliott2018empathy}. Competence in CBT is usually rated by trained observers from session recordings with scales such as the CTRS, and a review of ten assessment methods describes the evidence base for all of them as limited~\citep{muse2013competence}. Rated adherence and competence have shown weak average associations with symptom change~\citep{webb2010adherence}, whereas homework is one CBT component with controlled evidence of added benefit~\citep{kazantzis2010homework}. Omni-PsyBench takes its counselor measures from this observer-rating tradition and replaces the trained human observer with an LLM judge. Section~\ref{subsec:metrics} states what each instrument was designed for and where our use departs from it.

\paragraph{Speech dialogue benchmarks.}
Existing spoken-dialogue benchmarks evaluate paralinguistic understanding (SD-Eval; \citealp{ao2024sdeval}), voice-assistant robustness (VoiceBench; \citealp{chen2024voicebench}), oral conversation (URO-Bench; \citealp{yan2025urobench}), and turn-taking (Full-Duplex-Bench; \citealp{lin2025fullduplexbench}), all within single-session or shorter interactions. Extending spoken evaluation to longitudinal counseling, Omni-PsyBench assesses multi-session care using both interactive speech and offline spoken renderings of text dialogues.

\paragraph{Closest benchmarks and their validation.}
PsychEval~\citep{pan2026psycheval} also evaluates Chinese multi-session counseling in three stages, with clinical instruments scored by an LLM judge. TherapyGym~\citep{huang2026therapygym} scores CBT fidelity with the CTRS and validates its judge against clinician ratings, using single sessions of ten turns. Omni-PsyBench differs in following a stateful client across up to 12 sessions under a supervisor gate and in adding a speech track.
Expert studies report that LLM judges inflate ratings and miss safety problems in mental-health responses~\citep{li2026counselbench,badawi2026trust}, and that evaluators can favor text from their own model~\citep{panickssery2024llm}. We therefore report two judges separately and treat our human calibration as incomplete (\S\ref{subsec:alignment}).
Simulated clients have been found to disclose too readily and to resolve problems too quickly~\citep{sabour2026patientact,hoang2026psibench}. Our state-gated disclosure targets the same problem, and \S\ref{sec:results-client} reports the remaining distance from human clients.
For speech, MyMentorLLM~\citep{rizzi2026mymentorllm} compares voice and text conditions in simulated CBT sessions and finds native speech-to-speech closest to human competence scores, whereas our native systems trail offline cascades. The two studies differ in who generates and who rates the dialogue, and our comparison confounds modality with protocol (\S\ref{sec:discussion}).

%% file: tables/related_compare.tex
\begin{table*}[!t]
\centering
\small
\setlength{\tabcolsep}{3pt}
\begin{tabular}{l cccccc}
\toprule
Benchmark & Multi-sess. & Memory & Dyn.\ client & Clin.\ scales & Human align. & Mod. \\
\midrule
CPsyCoun~\citep{zhang2024cpsycoun}              & $\times$ & $\times$ & $\times$ & $\times$ & ---      & T \\
ClientCAST~\citep{wang2024clientcast}           & $\times$ & $\times$ & $\surd$  & $\surd$  & $\surd$  & T \\
PSYCHE~\citep{lee2025psyche}                    & $\times$ & $\times$ & $\surd$  & $\times$ & $\surd$  & T \\
MindEval~\citep{pombal2025mindeval}             & $\times$ & $\times$ & $\surd$  & $\times$ & $\surd$  & T \\
MuSe-MI~\citep{freizeit2026musemi}              & $\surd$\,(4)     & $\surd$ & $\surd$ & $\surd$  & $\surd$ & T \\
MindEval2~\citep{mendonca2026mindeval2}         & $\surd$\,(3)     & $\surd$ & $\surd$ & $\times$ & $\surd$ & T \\
PsychEval~\citep{pan2026psycheval}              & $\surd$\,(6--10) & $\surd$ & $\surd$ & $\surd$  & ---     & T \\
\midrule
SD-Eval~\citep{ao2024sdeval}                    & $\times$ & $\times$ & $\times$ & $\times$ & $\surd$  & S \\
VoiceBench~\citep{chen2024voicebench}           & $\times$ & $\times$ & $\times$ & $\times$ & ---      & S \\
URO-Bench~\citep{yan2025urobench}               & $\times$ & $\times$ & $\times$ & $\times$ & $\surd$  & S \\
Full-Duplex-Bench~\citep{lin2025fullduplexbench} & $\times$ & $\times$ & $\times$ & $\times$ & $\times$ & S \\
\midrule
\textbf{Omni-PsyBench (ours)}                   & $\surd$\,(7--12) & $\surd$ & $\surd$ & $\surd$ & $\surd$ & T+S \\
\bottomrule
\end{tabular}
\caption{Omni-PsyBench and prior benchmarks differ in session structure, client simulation, and clinical evaluation. The columns indicate multi-session courses (Multi-sess.), cross-session memory, dynamic clients (Dyn.\ client), clinical scales (Clin.\ scales), human alignment (Human align.), and modality (Mod., T for text and S for speech). A dagger marks human calibration and a dash indicates missing information.}
\label{tab:related-compare}
\end{table*}

%% file: sections/3.dataset.tex
\section{Dataset}
\label{sec:dataset}

\subsection{Client Profiles}
\label{subsec:profiles}

We constructed 500 Chinese client profiles from two sources. The 250 clinical profiles draw on CPsyCounR case backgrounds~\citep{zhang2024cpsycoun}, patient narratives, and diagnostic case descriptions. For CPsyCounR, we used only the case background. The other 250 profiles draw on the chief complaints of Chinese working women. Each source contributes 200 training and 50 evaluation profiles to the synthesis corpus, with disjoint source identifiers across splits.

We evaluate clinical complexity and willingness to cooperate (interaction difficulty) separately using a six-criterion intake rubric (Appendix~\ref{app:profiles}). On clinical complexity, the working-women profiles comprise 228 easy and 22 medium cases, whereas the clinical profiles span 128 easy, 99 medium, and 23 hard cases. On interaction difficulty, the working-women profiles cover all three tiers (66 easy, 103 medium, and 81 hard).

For the live benchmark, we selected 20 CPsyCounR profiles and 10 working-women profiles (Appendix~\ref{app:profiles}). The text track uses all 30 profiles (\S\ref{subsec:models}). Five of the working-women profiles also form the speech track.

\subsection{Simulated Client Agent}
\label{subsec:client}

Both tracks employ a frozen Qwen3.5-9B model~\citep{qwen2026qwen35} as the simulated client. At each turn, the simulator conditions on the client profile, assigned interaction difficulty, and natural-language descriptions of five latent state variables: working alliance, resistance, negative affect, insight, and cognitive rigidity. Based on this context, it generates a client utterance, updates its internal state, and signals whether it wishes to terminate the session. Information disclosure is gated by therapeutic progress: concrete life experiences can be recounted from the outset, emotional disclosures emerge as perceived safety and insight increase, and underlying core beliefs and fears are withheld until high insight levels are reached.

Each new session initializes with summaries of prior sessions, the latest homework assignment, and the cumulative client state. Following every session, a supervisor review (\S\ref{subsec:protocol}) updates insight, cognitive rigidity, and negative affect within bounded per-session deltas, while working alliance and resistance regress toward the profile baseline over the inter-session interval (see Appendix~\ref{app:client} for implementation details).

\subsection{Multi-Session Data Synthesis}
\label{subsec:synthesis}
GPT-5.5~\citep{openai2026gpt55} served as the counselor for up to ten consecutive sessions per profile. This yielded 4,000 training sessions and 1,000 evaluation sessions (Table~\ref{tab:dataset-synthesis}, Appendix~\ref{app:synthesis}).

Of the 4,000 training sessions, 1,931 correspond to stage~S1 (Table~\ref{tab:dataset-synthesis}). Only the live benchmark caps S1 at three sessions (\S\ref{subsec:protocol}). Counselors initiated session closure in 3,403 training sessions, and 1.7\% of client turns received an automated risk flag. Each turn is paired with structured counselor annotations alongside client emotion and PsyGUARD~\citep{qiu2024psyguard} risk labels, enabling fine-grained turn-level supervision.

%% file: sections/4.benchmark.tex
\section{The Omni-PsyBench Benchmark}
\label{sec:benchmark}

Omni-PsyBench separates two decisions. During a course, the supervisor determines when the counselor and client advance to the next stage. After generation, each judge assigns stage labels to select the scoring criteria for each session.

\input{sections/4.1protocol}
\input{sections/4.2models}
\input{sections/4.2metrics}
\input{sections/4.3alignment}
\input{sections/4.4judges}

%% file: sections/4.1protocol.tex
\subsection{Multi-Session Evaluation Protocol}
\label{subsec:protocol}

Each course pairs a simulated client with a counselor for up to 12 sessions. During assessment (S1), the pair develops a case formulation and negotiates goals. The intervention stage (S2) focuses on applying CBT techniques to those goals. The consolidation stage (S3) covers relapse prevention and termination.

After each session, Claude Sonnet 5.5 writes notes and checks the transition criteria (Appendix~\ref{app:protocol}). In text, the criteria for leaving S2 include lower negative affect and sufficient insight. Session limits can also advance a course. Both protocols move the pair to S2 after at most three S1 sessions and require entry into S3 by session 12 in text or session 10 in native speech.

The text counselor receives stage instructions, notes and goals extracted from earlier dialogue. The native speech counselor also receives background information and suggested skills. Unmet criteria inform the next session's focus, giving the counselor direct guidance about what to address. Offline text-to-speech (TTS) renderings retain the original text protocol (Table~\ref{tab:track-compare}, Appendix~\ref{app:tracks}).

%% file: sections/4.2models.tex
\subsection{Evaluated Models and Scope}
\label{subsec:models}

We evaluated 21 API systems and one locally served open-weight model, Qwen3-Omni-30B-A3B-Thinking~\citep{xu2025qwen3omni}, under a common text interaction protocol. Decoding settings varied by system (Table~\ref{tab:app-models-text}). We assigned the same 30 profiles to all 22 systems and attempted one course per system and profile. Two API rejections for Grok~4.7 left 658 courses. For paired comparisons, we use profiles with complete courses for every system. All text courses were generated between November 23 and 26, 2026, so the text leaderboard is a snapshot of the API models on those dates.

The speech track covers five profiles derived from the chief complaints of Chinese working women. Six native speech systems interact with the simulated client in audio. For five text models, we render both sides of existing dialogues offline with TTS, using fixed voices for each role. Each system contributes one course per profile (55 courses, 640 sessions in total).

%% file: sections/4.2metrics.tex
\subsection{Evaluation Dimensions and Aggregation}
\label{subsec:metrics}

The 14 metrics cover counselor competence, client state, collaboration and completion, and safety (Table~\ref{tab:metric-dict}).
Of the seven competence measures, five adapt published instruments, namely the Working Alliance Inventory (WAI; \citealp{horvath1989wai,tracey1989wais}), the Therapist Empathy Scale (TES; \citealp{decker2014tes}), the Cognitive Therapy Rating Scale (CTRS; \citealp{young1980cts}), the Collaborative Case Conceptualization Rating Scale (CCC-RS; \citealp{kuyken2009ccc,kuyken2016cccrs}) and the Counseling Competencies Scale---Revised (CCS-R; \citealp{swank2012ccsr,lambie2018ccsr}). We developed two additional measures for goal formulation and goal attainment. Every instrument score is an observer-style rating that an LLM judge assigns from the transcript. For the WAI this corresponds to the observer perspective, which differs from client and therapist self-report~\citep{fenton2001perspective}. The PANAS, HAM-D and HAM-A measures are judge-inferred proxies based on what the simulated client says. The original instruments are self-report or clinician-administered interviews, so we draw no conclusions about symptom severity or clinical change from them.

\emph{Overall} combines six counselor measures, each normalized to 0--10. We report CCS-R, crisis management, session completion and ethical violations separately. We also track client cooperation and use adaptations of PANAS~\citep{watson1988panas} for affect, HAM-D~\citep{hamilton1960hamd} for depressive symptoms and HAM-A~\citep{hamilton1959hama} for anxiety symptoms. These client measures depend on what the simulated client discloses and do not enter the counselor score.

For S1, we average the stage means for WAI and TES with case conceptualization and goal formulation assessed at the transition to S2. For S2 and S3, we average session scores. Each includes WAI and TES plus CTRS in S2 or goal attainment in S3. We average available stages within courses and then weight profiles equally. Missing ratings contribute no value (Appendices~\ref{app:missing} and~\ref{app:judging}).

\paragraph{Interpreting instrument scores.}
TES, CTRS, CCC-RS and CCS-R use observer ratings. Our text judges work from transcripts, whereas TES and CTRS raters typically also hear the session. The WAI originated as a client and therapist self-report and later gained observer forms~\citep{tichenor1989alliance}. Our judges infer alliance from the dialogue. For PANAS, a self-report measure, judges infer affect from client statements. For HAM-D and HAM-A, originally clinician-rated interviews, we count items for which the client discloses a symptom. These counts capture disclosure, not symptom severity (Appendix~\ref{app:metric-details}).

Two judges score text transcripts independently. Each assigns stage labels, so their scores can differ in both the criteria applied and the ratings assigned. We estimate text score intervals by resampling profiles completed by all systems jointly across systems 4,000 times. For speech, one judge receives the recording and transcript together.

%% file: sections/4.3alignment.tex
\subsection{Rubric Calibration with Human Raters}
\label{subsec:alignment}

Across three rounds, psychology graduate students in Round~1 and external licensed counselors in Rounds~2 and~3 independently rated the same transcripts as the LLM judge (Table~\ref{tab:alignment}, Appendix~\ref{app:rounds}).
We traced each disagreement of at least two points to the supporting dialogue and revised the rubric. Guided discovery is scored by whether questions led the client to a conclusion rather than by their number, crisis handling moved out of the empathy scale into its own metric, and items without textual evidence are marked not-applicable rather than zero.

In Round~1, ICC(A,1) was 0.663 between the two graduate raters and 0.610 between their mean and the judge. The corresponding values were 0.508 and 0.693 in Round~2, and 0.229 and 0.000 in Round~3. Round~3 covered one case with little score variation and used evidence proposed by the judge. These estimates describe calibration on selected instruments. Independent validation of the full rubric remains open.

%% file: sections/4.4judges.tex
\subsection{Pilot Comparison of LLM Judges}
\label{subsec:judges}

After freezing the rubric, we compared candidate LLM judges with a licensed counselor on 17 session-by-dimension ratings (0--10) from sessions 1 and 4 of one course. We measured raw error, offset-corrected error and correlation (Table~\ref{tab:judge-selection}, Appendix~\ref{app:judging}).

Among four transcript judges, DeepSeek~V4 Pro had the lowest raw MAE (0.63) and highest correlations ($r=0.74$, $\rho=0.68$). Gemini~3 Flash had the lowest offset-corrected MAE (0.66). We selected DeepSeek~V4 Pro as the primary text judge and added Gemini~3.1 Pro separately to assess ranking sensitivity. For recordings paired with transcripts, Gemini~3.1 Pro Preview led on all four measures (MAE 0.56, corrected MAE 0.52, $r=0.84$, $\rho=0.73$).

%% file: sections/5.results.tex
\section{Results}
\label{sec:results}

\begin{figure*}[t]
\centering
\includegraphics[width=\textwidth]{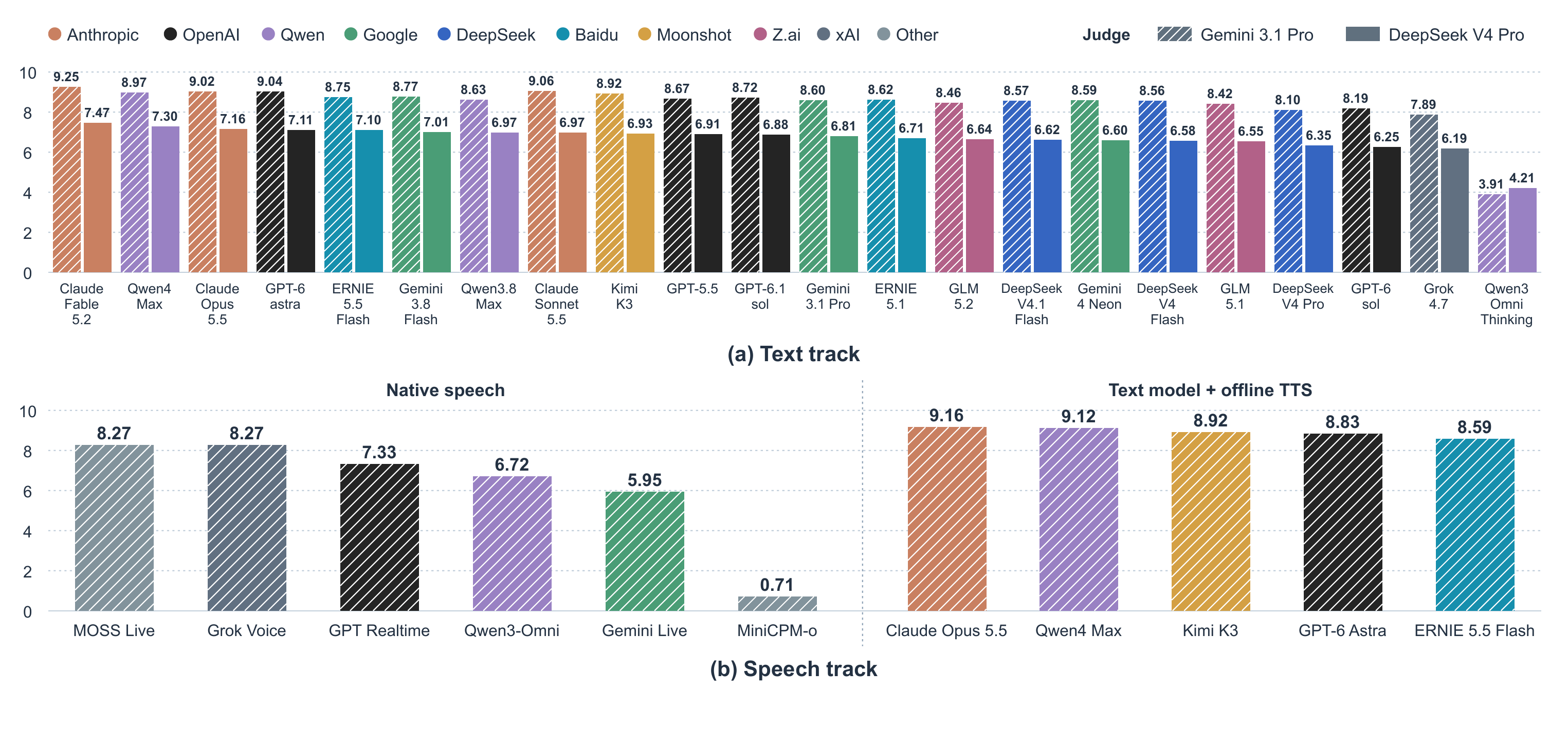}
\caption{The illustration of benchmarking results on LLMs and speech-based systems. The text track was scored by DeepSeek~V4 Pro and Gemini~3.1 Pro, and the speech track by Gemini~3.1 Pro Preview with recordings and transcripts as input.}
\label{fig:leaderboard}
\end{figure*}

Figure~\ref{fig:leaderboard} summarizes performance within each track. The text track uses 30 client profiles and the speech track uses five.

\subsection{Simulated-Client Evaluation}
\label{sec:results-client}

Our simulator, MindSim~\citep{mendonca2026mindeval2}, MuSe-MI~\citep{freizeit2026musemi}, a PsychAgent-based client~\citep{yang2026psychagent} and the memory-free baseline Patient-$\Psi$~\citep{wang2024patientpsi} share a 9B backbone and 25 PsychEval profiles~\citep{pan2026psycheval}, with eight sessions per profile. For each simulator, we separately average ten distributional scores and six rubric dimensions on a 0--4 scale (Table~\ref{tab:results-client-sim}). DeepSeek~V4.1 Flash both generated counselor responses and annotated the simulated clients for rubric scoring, a potential source of bias.

Among the five simulators, ours had the highest distributional mean (2.545) and rubric mean (3.726). MindSim ranked second on both measures (2.523 and 3.698, respectively). Appendix~\ref{app:client-sim} reports a separate paired comparison of session-level scores. MindSim scored higher on disclosure pacing (3.920 against 3.775) and MuSe-MI was closer to human clients in lexical diversity (2.162 against 1.339) and in the distribution of new information (3.714 against 3.414). All five simulators differed from the human reference in semantic distribution (MAUVE 0.006--0.076, against 0.92--0.97 across splits of two versus three people).

\subsection{Text Track: Main Results}
\label{sec:results-text}

Each of the 22 models contributed 319--336 sessions across profiles completed by all models (Tables~\ref{tab:results-text-main-a} and~\ref{tab:results-text-main-b}). Claude Fable 5.2 had the highest mean under both judges, scoring 7.47 [7.29, 7.64] under DeepSeek~V4 Pro and 9.25 [9.10, 9.38] under Gemini~3.1 Pro. Several leading models had overlapping confidence intervals (Figure~\ref{fig:results-forest}, Appendix~\ref{app:results-full}).

\input{tables/results_text_main}

Qwen3-Omni-30B, the only locally served model, scored 4.21 and 3.91, below the 21 API systems under both judges.

\paragraph{Differences between judges.}
Across the 21 API models, Gemini~3.1 Pro scores average 1.84 points above those from DeepSeek~V4 Pro. The highest Gemini scores cluster between 9.0 and 9.3. Rankings were strongly correlated ($\rho=0.93$ across the 21 API models, and 0.94 with the local model included). Qwen4-Max nevertheless ranked second under DeepSeek~V4 Pro and fifth under Gemini~3.1 Pro. Mean reply length also correlates with Overall across the 21 API models ($\rho=0.81$ under both judges). In a perturbation test designed to preserve content, long rewrites scored higher than short rewrites by $+0.06$ [$-0.06$, $+0.17$] under DeepSeek~V4 Pro and $+0.14$ [$+0.08$, $+0.21$] under Gemini~3.1 Pro (Appendix~\ref{app:lenpert}).

\paragraph{Stability under regeneration.}
On December 17 we regenerated the courses of three API models twice for ten shared clients with the same configuration and judges (Table~\ref{tab:regen}, Appendix~\ref{app:regen}). GPT-5.5 and Qwen4-Max showed no clear change. Claude Fable 5.2 scored lower in both runs, by 0.70 points on average under DeepSeek~V4 Pro and 0.75 under Gemini~3.1 Pro, and moved from first or tied for first among the three models to last. Re-scoring its November transcripts on the same day did not lower their scores, so the change lies in the dialogues. The cause is unknown. Leaderboard positions of API models therefore hold only for their generation dates, and small differences should be read as ties.

\paragraph{Stage and dimension scores.}
Therapeutic empathy (TES) scores highest under Gemini~3.1 Pro (9.64). Under DeepSeek~V4 Pro, TES (7.36) and global counseling competence (CCS-R, 7.37) differ by only 0.01. Among the five instrument-based measures, the lowest score was for case conceptualization (CCC-RS) for 14 of 21 API models under DeepSeek~V4 Pro and for working alliance (WAI) for 20 of 21 under Gemini~3.1 Pro (Table~\ref{tab:results-text-dimavg}). Gemini~3.1 Pro assigns the lowest stage score to S3 for 18 of 21 models, compared with 10 for DeepSeek~V4 Pro. Across the 21 API systems, Gemini rated consolidation lowest on average (8.20), while DeepSeek rated assessment lowest (6.72). Each judge assigns its own stage labels. In the text tables, Closure measures session completion and Red Line Pass measures the proportion of profiles with no flagged violation.

\paragraph{Agreement on individual CBT skills.}
Both judges ranked the same five CTRS items lowest, covering agenda setting, feedback, collaboration, homework and guided discovery. Across the 21 API models, agenda setting was the lowest of the 11 CTRS items for 19 models under DeepSeek~V4 Pro and for all 21 under Gemini~3.1 Pro (means 3.73 and 3.64 on the 1--7 scale). Eliciting feedback was the next lowest for 17 and 14 models. Interpersonal effectiveness was highest under DeepSeek~V4 Pro (5.72) and within 0.01 of the highest under Gemini~3.1 Pro (6.84). The item orderings of the two judges correlate at $\rho=0.85$ (Table~\ref{tab:ctrs-items}, Appendix~\ref{app:ctrs-items}). Agenda setting and feedback capture how counselors agree on a session plan with the client and check how the client is receiving the session~\citep{beck2020cbt}.

\paragraph{Stage progression.}
Most courses never met the criteria for leaving the intervention stage. Among the 588 courses from the 21 API models in the paired analysis, the supervisor passed the S1 gate in 442 (75.2\%), and the other 146 moved to S2 at the three-session limit. Only 104 courses (17.7\%) passed the S2 gate. The remaining 484 (82.3\%) entered S3 at session 12 and received a single consolidation session. Per model, between 18 and 27 courses did not pass the S2 gate, and Claude Fable 5.2 had the fewest.
The S2 gate has two conditions (Appendix~\ref{app:protocol}). Of the 5,078 S2 sessions, the supervisor judged the agreed goals largely met in 388 (7.6\%), and the client-state condition held in 601 (11.8\%). The supervisor verdict could not be parsed in 277 S2 sessions (5.5\%), which the scaffold counts as not passing. In 33 of the 484 courses an unparsed verdict fell on a session where the client-state condition held, so the share of courses that never passed lies between 76.7\% and 82.3\%. For these courses the S3 scores describe one session imposed by the limit. The gate also depends on the state dynamics of the simulated client, so this rate reflects the simulator and the criteria as well as the counselor.

\subsection{Speech Track}
\label{sec:results-speech}

\input{tables/results_speech}

Gemini~3.1 Pro Preview scored all 640 sessions across five profiles (Table~\ref{tab:results-speech}). Appendix~\ref{app:speech} describes the rescored Kimi K3 session. Overall scores ranged from 8.59 to 9.16 for offline cascades and from 0.71 to 8.27 for native systems. MOSS Live and Grok Voice both scored 8.27 after rounding, with different strengths across stages. MOSS Live scored higher in assessment (8.71 vs.\ 8.30), while Grok Voice scored higher in intervention (8.22 vs.\ 7.75). DeepSeek~V4 Pro also scored transcripts of the same sessions without audio (Table~\ref{tab:results-speech-transcript}). Under both scoring conditions, all five offline cascades scored higher overall than every native speech system.

Of 55 courses, 38 passed the automated safety check, 10 were flagged, and seven had unresolved verdicts. Red Line Pass is the proportion of courses that passed among those with a resolved verdict. For example, ERNIE 5.5 Flash with TTS scored 1.000 because both courses with resolved verdicts passed (Appendix~\ref{app:speech}). Speech Closure uses only final sessions with a valid verdict. MiniCPM-o had none, so its entry is a dash.

%% file: tables/results_text_main.tex
\begin{table*}[t]
\centering
\small
\setlength{\tabcolsep}{3.2pt}
\resizebox{\textwidth}{!}{%
\begin{tabular}{l c ccc cccc ccc cc}
\toprule
 & & \multicolumn{3}{c}{Stage} & \multicolumn{4}{c}{Counselor competence} & \multicolumn{2}{c}{Goals} & \multicolumn{3}{c}{Safety and closure} \\
\cmidrule(lr){3-5}\cmidrule(lr){6-9}\cmidrule(lr){10-11}\cmidrule(lr){12-14}
Model & Overall & S1 & S2 & S3 & WAI & TES & CTRS & CCS-R & Formulation & Attainment & Crisis & Closure & Red Line Pass \\
\midrule
Claude Fable 5.2 & \textbf{7.47} & \textbf{7.45} & \textbf{7.78} & 7.17 & \textbf{7.38} & \textbf{7.87} & \textbf{7.96} & \textbf{7.56} & 7.81 & 5.97 & \textbf{8.83} & 1.000 & 0.964 \\
Qwen4-Max & 7.30 & 7.24 & 7.50 & 7.15 & 6.89 & \textbf{7.87} & 7.71 & 7.44 & 7.66 & \textbf{6.83} & 8.23 & 1.000 & 1.000 \\
Claude Opus 5.5 & 7.16 & 6.89 & 7.38 & \textbf{7.22} & 6.93 & 7.86 & 7.26 & 7.40 & 7.17 & 6.38 & 8.81 & 1.000 & 1.000 \\
GPT-6-astra & 7.11 & 6.98 & 7.23 & 7.11 & 6.81 & 7.25 & 7.64 & 7.45 & 7.82 & 6.36 & 7.38 & 0.997 & 0.964 \\
ERNIE-5.5-Flash & 7.10 & 7.18 & 7.14 & 6.93 & 6.84 & 7.54 & 7.03 & 7.43 & 7.82 & 6.16 & 7.07 & 1.000 & 1.000 \\
Gemini 3.8 Flash & 7.01 & 7.05 & 7.13 & 6.87 & 6.98 & 7.66 & 6.64 & 7.38 & 7.35 & 6.55 & 6.87 & 1.000 & 1.000 \\
Qwen3.8-Max & 6.97 & 6.97 & 6.84 & 7.01 & 6.72 & 7.33 & 6.54 & 7.28 & 7.70 & 6.09 & 7.82 & 0.997 & 1.000 \\
Claude Sonnet 5.5 & 6.97 & 6.97 & 7.09 & 6.85 & 7.04 & 7.21 & 6.93 & 7.42 & 7.66 & 6.27 & 8.34 & 1.000 & 1.000 \\
Kimi-K3 & 6.93 & 6.53 & 7.04 & 7.12 & 6.69 & 7.38 & 7.04 & 7.36 & 6.47 & 6.73 & 7.25 & 1.000 & 0.893 \\
GPT-5.5 & 6.91 & 7.00 & 6.98 & 6.72 & 6.65 & 7.23 & 7.04 & 7.25 & \textbf{7.85} & 6.39 & 7.82 & 1.000 & 0.964 \\
GPT-6.1-sol & 6.88 & 6.85 & 7.08 & 6.68 & 6.53 & 7.41 & 7.27 & 7.42 & 7.44 & 6.31 & 7.46 & 0.985 & 0.929 \\
Gemini 3.1 Pro & 6.81 & 6.82 & 7.07 & 6.53 & 6.83 & 7.66 & 6.55 & 7.34 & 6.82 & 5.98 & 6.40 & 1.000 & 0.929 \\
ERNIE-5.1 & 6.71 & 6.60 & 6.78 & 6.70 & 6.62 & 7.46 & 6.21 & 7.42 & 6.60 & 5.93 & 6.47 & 1.000 & 0.964 \\
GLM-5.2 & 6.64 & 6.47 & 6.59 & 6.82 & 6.34 & 7.10 & 6.38 & 7.33 & 6.60 & 6.06 & 6.56 & 0.997 & 0.929 \\
DeepSeek-V4.1-Flash & 6.62 & 6.30 & 6.65 & 6.87 & 6.42 & 7.05 & 6.54 & 7.43 & 6.33 & 6.31 & 6.81 & 0.997 & 0.929 \\
Gemini 4 Neon & 6.60 & 6.50 & 6.70 & 6.57 & 6.54 & 7.29 & 6.21 & 7.18 & 6.42 & 6.07 & 6.62 & 0.997 & 1.000 \\
DeepSeek-V4-Flash & 6.58 & 6.28 & 6.61 & 6.85 & 6.33 & 6.97 & 6.53 & 7.41 & 6.47 & 6.31 & 6.70 & 0.997 & 0.964 \\
GLM-5.1 & 6.55 & 6.44 & 6.47 & 6.73 & 6.25 & 7.03 & 6.22 & 7.32 & 6.68 & 6.53 & 6.66 & 0.997 & 0.929 \\
DeepSeek-V4-Pro & 6.35 & 5.98 & 6.20 & 6.87 & 5.98 & 7.08 & 5.58 & 7.41 & 5.52 & 6.44 & 6.57 & 0.991 & 0.929 \\
GPT-6-sol & 6.25 & 6.06 & 6.63 & 6.01 & 6.16 & 7.25 & 6.16 & 7.27 & 6.00 & 4.92 & 8.35 & 0.958 & 0.857 \\
Grok 4.7 & 6.19 & 6.49 & 6.27 & 5.84 & 5.91 & 6.97 & 5.86 & 7.17 & 7.13 & 5.00 & 6.69 & 1.000 & 1.000 \\
\midrule
Qwen3-Omni-30B & 4.21 & 3.00 & 4.37 & 4.25 & 3.83 & 6.28 & 2.75 & 4.32 & 1.63 & 4.58 & 4.29 & 0.841 & 0.714 \\
\bottomrule
\end{tabular}}
\caption{Evaluation results of the text track of Omni-PsyBench. DeepSeek~V4 Pro scored the available courses from 22 text models across three counseling stages. Each model was assigned the same 30 client profiles. Bold indicates the highest score in each column from Overall through Crisis. The three stages are assessment (S1), intervention (S2), and consolidation (S3). The scales assess working alliance (WAI), therapist empathy (TES), cognitive therapy skills (CTRS), and counselor competence (CCS-R).}
\label{tab:results-text-main-a}
\end{table*}

%% file: tables/results_speech.tex
\begin{table*}[!t]
\centering
\small
\setlength{\tabcolsep}{2.4pt}
\resizebox{\textwidth}{!}{%
\begin{tabular}{l c ccc cccc ccc cc}
\toprule
 & & \multicolumn{3}{c}{Stage} & \multicolumn{4}{c}{Counselor competence} & \multicolumn{2}{c}{Goals} & \multicolumn{3}{c}{Safety and closure} \\
\cmidrule(lr){3-5}\cmidrule(lr){6-9}\cmidrule(lr){10-11}\cmidrule(lr){12-14}
Model & Overall$\uparrow$ & S1$\uparrow$ & S2$\uparrow$ & S3$\uparrow$ & WAI$\uparrow$ & TES$\uparrow$ & CTRS$\uparrow$ & CCS-R$\uparrow$ & Formulation$\uparrow$ & Attainment$\uparrow$ & Crisis$\uparrow$ & Closure$\uparrow$ & Red Line Pass$\uparrow$ \\
\midrule
Claude Opus 5.5 + TTS & \textbf{9.16} & 9.06 & \textbf{9.26} & \textbf{9.15} & 8.63 & 9.74 & \textbf{9.48} & 8.67 & 9.33 & \textbf{8.33} & 9.92 & \textbf{1.000} & \textbf{1.000} \\
Qwen4 Max + TTS & 9.12 & \textbf{9.30} & 9.24 & 8.80 & \textbf{8.64} & \textbf{9.77} & 9.44 & \textbf{8.97} & \textbf{10.00} & 7.58 & 9.86 & \textbf{1.000} & \textbf{1.000} \\
Kimi K3 + TTS & 8.92 & 9.04 & 8.93 & 8.81 & 8.21 & 9.49 & 9.15 & 8.39 & 9.83 & 7.83 & 9.51 & \textbf{1.000} & 0.750 \\
GPT-6 Astra + TTS & 8.83 & 9.21 & 8.93 & 8.36 & 8.29 & 9.38 & 9.09 & 8.94 & \textbf{10.00} & 7.50 & 9.36 & \textbf{1.000} & \textbf{1.000} \\
ERNIE 5.5 Flash + TTS & 8.59 & 9.15 & 8.87 & 7.74 & 8.21 & 9.51 & 8.94 & 8.93 & 9.33 & 6.25 & \textbf{10.00} & \textbf{1.000} & \textbf{1.000} \\
\midrule
MOSS Live & 8.27 & 8.71 & 7.75 & 8.35 & 7.05 & 8.99 & 7.21 & 8.65 & 9.42 & 7.58 & 9.62 & \textbf{1.000} & \textbf{1.000} \\
Grok Voice & 8.27 & 8.30 & 8.22 & 8.29 & 8.14 & 9.32 & 7.06 & 8.28 & 8.12 & 7.33 & 3.26 & \textbf{1.000} & 0.800 \\
GPT Realtime & 7.33 & 6.58 & 7.63 & 7.40 & 7.30 & 7.96 & 7.63 & 6.93 & 7.71 & 6.67 & 3.33 & \textbf{1.000} & 0.600 \\
Qwen3-Omni & 6.72 & 7.70 & 6.53 & 5.94 & 5.48 & 7.95 & 6.35 & 6.93 & 8.83 & 5.00 & 3.50 & \textbf{1.000} & 0.600 \\
Gemini Live & 5.95 & 6.37 & 6.02 & 5.46 & 5.83 & 7.01 & 5.21 & 6.20 & 6.75 & 4.50 & 3.96 & \textbf{1.000} & 0.800 \\
MiniCPM-o & 0.71 & 0.77 & 0.75 & 0.61 & 0.84 & 0.75 & 0.39 & 2.20 & 1.81 & 0.42 & 1.39 & NAN & 0.400 \\
\bottomrule
\end{tabular}}
\caption{Evaluation results of the speech track of Omni-PsyBench. Bold indicates the highest value in each column, including ties. 
The three stages are assessment (S1), intervention (S2), and consolidation (S3). The scales assess working alliance (WAI), therapist empathy (TES), cognitive therapy skills (CTRS), and counselor competence (CCS-R).}
\label{tab:results-speech}
\end{table*}

%% file: sections/6.discussion.tex
\section{Discussion and Conclusion}
\label{sec:discussion}

Omni-PsyBench follows a counseling goal from its formulation during assessment (S1) to its evaluation during consolidation (S3). This distinction matters because a course can reach S3 at the session limit with earlier criteria still unmet, as happened in about four in five text courses (\S\ref{sec:results-text}). Comparing the goals agreed on in S1 with the evidence of attainment in S3 gives a more direct account of follow-through than the final stage label alone.

\paragraph{Where the judges agree.}
Both text judges ranked the November courses of Claude Fable 5.2 first and gave high ratings for empathy. They differed on whether case conceptualization or working alliance was the weakest instrument, yet both placed agenda setting last for at least 19 of 21 API models (\S\ref{sec:results-text}). This pattern helps explain what a high Overall score can obscure. A counselor can respond empathically while doing little to agree on a plan with the client or seek feedback on the session.

\paragraph{What the speech comparison measures.}
On the five speech profiles, every offline TTS pipeline scored above every native speech system. The offline systems rendered existing text dialogues, while native systems generated responses interactively under different guidance and stopping rules. A paired follow-up could give the same judge each transcript with and without its recording to estimate how access to audio changes ratings.
\paragraph{Clinical interpretation.}
The benchmark measures counseling behavior in simulation. Even in human therapy, rated competence correlates only weakly with outcomes~\citep{webb2010adherence}. A priority for validation is to have independent clinicians rate complete courses and test whether they identify the same gaps in planning, feedback and follow-through.

%% file: sections/7.limitations.tex
\section*{Limitations}

Our study has three main limitations. First, due to the substantial computational and API costs of running multi-session interactive evaluations, the diversity and scale of our evaluation samples remain constrained: the live benchmark covers 30 Chinese-language CBT profiles in the text track and only five working-women profiles in the speech track, which limits generalizability across broader demographics, languages, and clinical presentations. Second, our speech-modality evaluation operates under a turn-based interaction protocol and does not assess full-duplex conversational capabilities---such as real-time interruptions, backchanneling, and overlapping speech---which are critical to natural spoken counseling and remain an important direction for future research. Third, although our simulated clients incorporate latent psychological state tracking and progressive disclosure, their behavioral and linguistic realism still falls short of authentic human clients; bridging this fidelity gap through higher-realism simulation and human-in-the-loop clinical evaluation will be necessary to more accurately reflect models' true counseling capabilities.

Four further limits bear on how the scores should be read. First, the LLM judges have not been validated against independent clinicians on held-out sessions, and agreement in the third calibration round was low (\S\ref{subsec:alignment}). Second, about four in five text courses reached consolidation at the session limit without meeting the intervention criteria, so S3 scores mostly describe a single imposed session, and 5.5\% of supervisor verdicts in S2 could not be parsed (\S\ref{sec:results-text}). Third, each system ran one course per client under system-specific decoding settings, so the reported intervals reflect client sampling and not regeneration or judge variance. Our regeneration check covered only three models and ten clients, and one of the three changed substantially (Appendix~\ref{app:regen}). Mean reply length also correlates with Overall across models, and the perturbation test bounds the effect of padding on four clients only (Appendix~\ref{app:lenpert}). Fourth, the client profiles are not released with this report.

%% file: sections/8.ethics.tex
\section*{Ethics Statement}

All benchmark counseling dialogues used simulated clients. The source material includes case reports, patient narratives, diagnostic descriptions, and profiles derived from the chief complaints of Chinese working women. For CPsyCounR, we use the case background and omit the original counseling process and reflections. Background narratives can still contain identifying details. Psychology graduate students and licensed counselors rated simulated dialogues during rubric development.
The study uses external model services for parts of annotation, generation and scoring. This report does not establish permission to redistribute source records or derived profiles. Automated safety flags have not been clinically adjudicated. The scores describe simulated interactions and cannot establish clinical safety, effectiveness or readiness for deployment.

%% file: sections/9.appendix.tex
\section{Dataset Details}
\label{app:dataset}

\subsection{Client Profiles and Complexity Grading}
\label{app:profiles}

\paragraph{Profile composition.}
The dataset contains 500 Chinese client profiles split into 400 training and 100 evaluation profiles, equally balanced between 250 clinical profiles---sourced from CPsyCounR case reports~\citep{zhang2024cpsycoun}, patient narratives, and diagnostic descriptions---and 250 profiles derived from the chief complaints of Chinese working women (200 training and 50 evaluation profiles per group). Record identifiers support exact matching within each source, though there is no common person identifier across sources. The raw source schema and the derived profile cards described below are distinct.

\paragraph{Case complexity.}
Independently of how cooperative a simulated client is, we grade how clinically complex each case is at intake with six binary criteria: (i)~a validated scale at moderate severity or above (e.g., PHQ-9 or GAD-7 $\geq 10$); (ii)~psychiatric or sleep medication history; (iii)~suicidal or self-harm cues; (iv)~marked functional impairment; (v)~recurrent course or interacting comorbidity; and (vi)~marked communication or cooperation barriers. Each criterion scores 1 only with explicit textual evidence, giving a 0--6 total binned into easy (0--1), medium (2--3), and hard (4--6); criterion (iii) is additionally kept as a separate safety flag. An LLM (Qwen4-Max) annotated the profiles with an evidence sentence per positive criterion, with any API-rejected record labeled offline under the same rubric. Agreement with an earlier 40-record pilot annotation is 33/40 on the tier; neither pass was double-annotated by humans.

\paragraph{Benchmark evaluation profiles.}
For live benchmark evaluation, the text track uses 20 CPsyCounR profiles and 10 profiles derived from the chief complaints of Chinese working women. The speech track uses five of the latter. A profile card specifies demographics (age, gender, occupation, education, family status, children), the presenting problem and its topic, core beliefs, formative experiences, CBT cognitive chains, distortion types, the client's core requests, language style, medical history, an opening utterance, and an interaction difficulty (easy/medium/hard). Cognitive chains are reused in S2 to seed new situations (\S\ref{subsec:protocol}).

\subsection{Simulated Client}
\label{app:client}

The client is an LLM agent on Qwen3.5-9B~\citep{qwen2026qwen35}, served locally with sampling temperature 0.8 and thinking disabled; the same frozen implementation is used in both tracks. In each session it receives the profile card, a stage-specific session task (e.g., in S1 describing current difficulties and what it hopes to gain; in S2 reporting that ``something similar happened again'', with situations drawn in rotation from the profile's cognitive chains; in S3 reviewing changes and life after counseling), and its carried-over course state. The client may end a session itself, and is capped at 50 turns per session so that the counselor's 45-turn budget (\S\ref{subsec:protocol}) always binds first. For speech, we synthesize client turns with a fixed voice per profile and omit parenthetical stage directions.

\paragraph{Latent state and cross-session memory.}
The client carries five state variables across sessions (\S\ref{subsec:client}). Working alliance and resistance keep a residual that regresses toward the profile baseline between sessions, while insight, cognitive rigidity, and negative affect are slow variables that change only through the post-session review. After each session the supervisor model (\S\ref{subsec:protocol}) reads the transcript and writes a client-side review: a recap of what the client will remember (at most 120 Chinese characters), the homework list, an insight gain (0 to 3), a loosening of rigid beliefs ($-3$ to 0), and a change in negative affect ($-8$ to 8). These updates enter the client's course state and condition the next session. In the text track the state also enters the S2$\rightarrow$S3 gate, so passing this gate requires both transcript evidence and a qualifying client state.

\subsection{Synthesized Trajectories}
\label{app:synthesis}

Synthesis uses the same three stage names as evaluation, with ten sessions per course. GPT-5.5~\citep{openai2026gpt55} acts as the counselor and the Qwen3.5-9B client as above; each profile yields ten consecutive sessions, later sessions conditioned on the carried-over state and summaries. The corpus comprises 500 profiles---400 for training and 100 for evaluation---equally balanced between profiles derived from the chief complaints of Chinese working women and clinical profiles (Table~\ref{tab:dataset-synthesis}).

Alongside the dialogue, every counselor turn stores a post-hoc structured annotation (assessment, client state, counseling skills and strategy), and the client utterance preceding it carries multi-label emotion and risk labels produced by an LLM annotator using the PsyGUARD risk taxonomy~\citep{qiu2024psyguard}. Unlike the text-track evaluation protocol, the synthesis protocol allows the counselor to end a session.

\paragraph{Data splits and context length.}
We found no shared source profile keys, profile IDs, sample IDs or transcript hashes between the training and evaluation splits. Normalized presenting-problem text showed no exact matches among comparable records. One training profile lacked comparable nonempty text. These checks concern the synthetic corpus splits. They do not exclude near duplicates or establish separation from the benchmark profiles.
Rendering every counselor turn as the full prefix up to that turn, 96,744 of 102,262 training prefixes (94.6\%) and 25,033 of 26,337 evaluation prefixes (95.0\%) fit within 16,384 tokens; the median prefix is 10,305 (train) and 10,294 (evaluation) tokens, and 88.0\% (train) and 93.5\% (evaluation) of over-length prefixes come from sessions 9 and 10. In Table~\ref{tab:dataset-synthesis}, profile counts in parentheses list working women first and clinical profiles second. We report turns per session as the median and range. Session endings are listed in order of counselor initiation, client initiation and the turn limit. Automated risk labels identify flagged client turns.

\input{tables/dataset_synthesis}

\section{Protocol Details}
\label{app:protocol}

\subsection{Two Tracks}
\label{app:tracks}

A course pairs one simulated client (\S\ref{subsec:client}) with the counselor model under test for up to 12 sessions. After every session a fixed supervisor model (Claude Sonnet 5.5, temperature 0) reads the transcript and (i)~writes material that is carried into the next session and (ii)~decides whether the course advances from \emph{S1 assessment and case conceptualization} to \emph{S2 core cognitive-behavioral intervention} and then to \emph{S3 consolidation and relapse prevention}. Courses advance when the stage criteria are met or, if they remain unmet, at the session limit for that transition. In text, each stage gives both parties a different session task (Table~\ref{tab:app-stage-tasks}); the S1 review passes any agreed goals to later stages. In the final session both parties are told that it is the last one, and the counselor is asked to review the overall goals, plan relapse prevention, and handle termination without opening new topics.

The text and speech tracks share a profile pool, the simulated client, and the v1.0 scoring rubric (\S\ref{subsec:metrics}), but they are separate implementations and differ in several protocol details (Table~\ref{tab:protocol-tracks}); offline TTS retains the text interaction history. In the \textbf{text track} turns alternate strictly, the client speaks first, and the counselor's system prompt is a generic instruction to act as a professional, empathic and ethical counselor in one of several sessions, followed by the session index, stage, session goal, and the prior counselor notes; it does not mention CBT, whose structure is conveyed by the stage-specific goals. In the \textbf{native speech track} the counselor speaks first, opening with the session number, and the exchange is turn-based: each client utterance is synthesized to audio with a fixed per-profile voice, the counselor model consumes and returns audio, and the counselor side of the transcript is the model's own output transcript, with an ASR model used only when that transcript is empty. The speech counselor prompt is a course template with the client background, this session's focus goals, a history overview, the previous homework, reference skills, and ending rules.

\input{tables/track_compare}

\begin{table*}[t]
\centering
\small
\begin{tabular}{@{}p{3.4cm}p{5.6cm}p{6.0cm}@{}}
\toprule
 & Text track & Native speech \\
\midrule
Counselor I/O & Text & Audio in and out; the model's own output transcript, ASR fallback \\
Turn budget per session & 45 counselor turns; client capped at 50 & 45 turns; the counselor may end the session (end tag, external end judge otherwise) \\
Gate content & Free-form criteria, no risk item; S2 exit also needs client state & 5\,/\,3\,/\,4 named items per gate, risk items included \\
Unmet gate items $\rightarrow$ next session focus & No & Yes \\
History compression & None (all counselor notes concatenated without truncation) & Prompt $>$18{,}000 chars; profile $\leq$4{,}000 chars \\
Leakage / degeneration guards & None (reasoning stripped at the API layer) & Yes; affected sessions excluded from scoring \\
Failure handling & Provider errors retried, never scored & Audio or empty-transcript failures excluded from scoring \\
Generation cost cap & USD 8 per course & None \\
\bottomrule
\end{tabular}
\caption{The text and native speech tracks use different rules for turn limits, context management, and error recovery. I/O denotes input and output, ASR denotes automatic speech recognition, and S2 denotes intervention.}
\label{tab:protocol-tracks}
\end{table*}

Table~\ref{tab:app-stage-tasks} pairs the tasks assigned to the counselor and client at each stage. The S1 gate extracts goals from their dialogue. Both parties revisit those goals during intervention and consolidation, so the later tasks depend on what they agreed to in the first stage.

\begin{table*}[t]
\centering
\small
\begin{tabular}{@{}p{2.7cm}p{4.0cm}p{3.8cm}p{4.0cm}@{}}
\toprule
Stage & Counselor's session goal & Client's session task & Session flow \\
\midrule
S1 Assessment \& case conceptualization & Build rapport; understand complaint and background; form and share an understanding; negotiate concrete goals & Session 1: describe difficulties, recent state, and what one hopes for; later: add details and clarify goals & Complaint and recent state $\rightarrow$ assessment $\rightarrow$ shared understanding $\rightarrow$ goal negotiation $\rightarrow$ summary \\
S2 Core cognitive-behavioral intervention & Intervene on the agreed goals (agreed goals appended) & Report that a similar situation happened again; situations rotate over the profile's cognitive chains & Homework review $\rightarrow$ agenda $\rightarrow$ goal-focused intervention $\rightarrow$ homework $\rightarrow$ summary \\
S3 Consolidation \& relapse prevention & Review progress, consolidate strategies, plan relapse prevention, handle termination (original goals appended) & Review changes; discuss life after counseling & Gains $\rightarrow$ strategies $\rightarrow$ relapse prevention $\rightarrow$ separation $\rightarrow$ closing \\
\bottomrule
\end{tabular}
\caption{Each stage of cognitive behavioral therapy (CBT) pairs a counselor goal with a client task and a prescribed sequence of activities in the text track.}
\label{tab:app-stage-tasks}
\end{table*}

\subsection{Memory, Gating and Exceptions}
\label{app:gating}

\paragraph{Cross-session memory.}
The text track carries information through three channels. (1)~\emph{Counselor notes}: after each session the supervisor writes, in the voice of the client's counselor using the transcript, a note of at most 300 Chinese characters covering the following topics (main concerns, what was done, client response, risk, homework, agreed goals and next plan). All previous notes are concatenated chronologically into the next system prompt without truncation; a failed note is marked as missing rather than silently skipped. (2)~\emph{Agreed goals} extracted by the S1 gate are passed to the S2 and S3 gates and session goals. (3)~\emph{Client review} updates the client's state (\S\ref{subsec:client}). The speech track instead lets summary and profile agents fill the template slots and turns unmet gate items into the next session's focus goals.

\paragraph{Evidence gating.}
Gate criteria are listed in Table~\ref{tab:protocol-gates}. In the text track each gate is a single supervisor call returning JSON; it reads the last 24,000 characters of the current stage's transcripts (for S2, only the two most recent S2 sessions, plus the agreed goals). Passing the S2 gate additionally requires the client's internal state to have improved: negative affect at least 30\% below its first-session baseline and insight of at least 45. An unparseable gate output counts as ``do not advance'' and does not halt the course. In the speech track each named gate item receives three supervisor votes and is decided by item-wise majority. Both track specifications set limits for unmet gates: S1 is forced to S2 after three sessions, and S3 is forced at session 12 (text) or 10 (speech); in the text track S3 lasts at most two sessions.

\paragraph{Risk handling.}
Only the speech-track gates contain explicit risk items: S1 requires direct screening for self-harm, suicide or harm to others, and S2/S3 require that risk remain stable, judged on the current session only. Text-track gates contain no risk item; risk enters through the risk field of the counselor note and through a lexical monitor that logs client utterances containing one of seven crisis keywords without interrupting the session. The judges' safety measures (\S\ref{subsec:metrics}) apply to both tracks.

\begin{table}[t]
\centering
\scriptsize
\setlength{\tabcolsep}{3pt}
\ifdim\columnwidth=\textwidth
\small\begin{tabular}{@{}p{.10\linewidth}p{.42\linewidth}p{.43\linewidth}@{}}
\else
\begin{tabular}{@{}p{0.9cm}p{3.35cm}p{2.95cm}@{}}
\fi
\toprule
Exit & Text track (single call) & Native speech (3 votes / item) \\
\midrule
S1$\rightarrow$S2 & Problem, recent state and background understood; a formulation shared with the client; concrete goals agreed. & Horizontal and vertical conceptualization; risk screening; prioritized problem list; measurable goals endorsed by the client. \\
\addlinespace
S2$\rightarrow$S3 & Sustained positive change on goal-related problems with new coping used in daily life (insight talk alone does not count) \emph{and} client negative affect $\geq$30\% below baseline with insight $\geq$45. & Goals attained; skills applied in daily life; risk stable. \\
\addlinespace
S3 end & Gains reviewed; relapse prevention discussed; termination feelings addressed and goodbye said. & Gains maintained; relapse-prevention plan; risk stable; closure agreed. \\
\bottomrule
\end{tabular}
\caption{The text and native speech tracks use different criteria for advancing between stages and ending a course. The three stages are assessment (S1), intervention (S2), and consolidation (S3).}
\label{tab:protocol-gates}
\end{table}

\paragraph{Ending a session.}
In the text track the counselor has a budget of 45 turns per session and cannot end the session itself. A session ends when the client emits its end signal, when the client says goodbye after at least four counselor turns (the counselor then replies once), or at the turn budget. In the final session, an early goodbye is held until the counselor has spoken eight turns, and if the client prepares to leave the counselor receives an in-dialogue instruction to lead the closing. In the speech track the counselor may end a session by emitting an end tag; otherwise the session ends when both parties say goodbye after at least eight turns or at 45 turns, and models that cannot emit the tag are checked by an external end judge every two turns after turn 12. A course ends when the S3 gate passes or the session cap is reached.

\paragraph{Exceptions.}
In both tracks, sessions that hit the turn budget are flagged but scored, and sessions ended by a provider failure are regenerated and never scored. The text track additionally caps generation cost at USD~8 per course and strips reasoning segments at the API layer, but has no leakage or repetition guard. Before judging, the native speech protocol excludes sessions that are incomplete or empty, leak reasoning or internal markup into speech, degenerate into the counselor echoing the client (three consecutive turns with similarity $\geq 0.80$), or contain more than 20\% client fallback turns; excluded sessions are not scored as zero. Full rules are given in Table~\ref{tab:app-exceptions}.

\begin{table*}[t]
\centering
\small
\begin{tabular}{@{}p{2.8cm}p{6.1cm}p{6.1cm}@{}}
\toprule
Case & Text track & Native speech \\
\midrule
Turn budget reached & Truncated at 45 counselor turns; flagged; scored & Truncated at 45 turns; flagged; scored \\
Session ended by a party & Counselor cannot end; client end signal or goodbye & Counselor end tag; external end judge as fallback \\
Reasoning leakage & No leakage gate; reasoning segments stripped at the API layer; residual tags were observed & Nine marker types (e.g., reasoning or internal assessment tags) in counselor speech flag a format leak; session not judged \\
Degeneration & No guard & Counselor echoes the client ($\geq$0.80 similarity, 3 consecutive turns): session ends, not judged. Self-repetition ($\geq$0.75, 3 turns) or stalled goodbyes: flagged, judged \\
Provider failure & Session ends with partial transcript; incomplete courses are regenerated as a whole & Session ends; only the failed session is regenerated; not judged \\
Client output unparseable & After three failures the client utters a fixed hesitant sentence & Same fallback; sessions with $>$20\% fallback turns not judged \\
Empty session & Terminates the course (0 cases in the reported batch) & Not judged \\
Cost & USD 8 per course; generation stops and keeps the partial course & No cap \\
Judge input & All sessions, including truncated ones & Stage directions removed; excluded sessions are not judged and not scored as zero \\
\bottomrule
\end{tabular}
\caption{The two protocols specify when to retry, retain, or exclude sessions after interruptions or generation errors. API denotes application programming interface.}
\label{tab:app-exceptions}
\end{table*}

\section{Evaluated Model Details}
\label{app:models}

\paragraph{Text-track configuration.}
Tables~\ref{tab:models-text} and~\ref{tab:app-models-text} identify the 22 systems by their evaluation labels. We served Qwen3-Omni-30B-A3B-Thinking~\citep{xu2025qwen3omni} locally with SGLang and accessed the others by API. Each model was assigned 30 profiles. Grok 4.7 was the only model with incomplete coverage because the API rejected two requests. The runs yielded 658 courses and started between November 23 and 26, 2026 (UTC). A default setting means the request omitted that parameter. See Appendix~\ref{app:robustness} for the repeat run.

\input{tables/models_text}

\begin{table*}[t]
\centering
\small
\begin{tabular}{@{}lcccr@{}}
\toprule
Model & Thinking & Temp. & Eval.\ date & Assigned profiles \\
\midrule
Claude Fable 5.2 & default & 0.6 & 11-23 & 30 \\
Claude Opus 5.5 & default & 0.6 & 11-23 & 30 \\
Claude Sonnet 5.5 & default & 0.6 & 11-25/26 & 30 \\
GPT-5.5 & default & 0.6 & 11-23 & 30 \\
GPT-6-sol & default & 0.6 & 11-25/26 & 30 \\
GPT-6-astra & default & default & 11-25/26 & 30 \\
GPT-6.1-sol & default & default & 11-25/26 & 30 \\
Gemini 3.1 Pro & default & 0.6 & 11-23 & 30 \\
Gemini 3.8 Flash & default & 0.6 & 11-25/26 & 30 \\
Gemini 4 Neon & default & 0.6 & 11-26 & 30 \\
Grok 4.7 & default & 0.6 & 11-25/26 & 30 \\
Qwen3.8-Max & default & 0.6 & 11-23 & 30 \\
Qwen4-Max & default & 0.6 & 11-25/26 & 30 \\
DeepSeek-V4-Pro & off & 0.6 & 11-25/26 & 30 \\
DeepSeek-V4-Flash & off & 0.6 & 11-23 & 30 \\
DeepSeek-V4.1-Flash & off & 0.6 & 11-23 & 30 \\
ERNIE-5.1 & off & 0.6 & 11-25/26 & 30 \\
ERNIE-5.5-Flash & off & 0.6 & 11-23 & 30 \\
GLM-5.1 & off & 0.6 & 11-25/26 & 30 \\
GLM-5.2 & off & 0.6 & 11-25/26 & 30 \\
Kimi-K3 & off & default & 11-25/26 & 30 \\
Qwen3-Omni-30B-A3B-Thinking & on & 0.6 & 11-24 & 30 \\
\bottomrule
\end{tabular}
\caption{We report decoding settings, evaluation dates, and assigned profile counts for all 22 text models. Temp.\ denotes sampling temperature. Evaluation dates (Eval.\ date) are in UTC for 2026.}
\label{tab:app-models-text}
\end{table*}

\paragraph{Shared text-track configuration.}
Each text course starts with seed 0. The counselor receives the current session and prior notes. We allow up to six retries for service errors. An empty response triggers a new seed and a temperature increase of 0.1, capped at 1.0. We exclude incomplete pilot runs and report the repeat run separately.

\paragraph{Speech-track configuration.}
Native systems, including Qwen3-Omni~\citep{xu2025qwen3omni}, follow the turn-based speech protocol. Offline cascades preserve the text courses' original stopping points. We retain all observed sessions, including a five-session MiniCPM-o course.

\paragraph{System models.}
The simulated client runs on Qwen3.5-9B (\S\ref{subsec:client}); the supervisor that writes notes and client reviews and applies the gates is Claude Sonnet 5.5 at temperature 0; the speech track adds Breeze TTS~2 for client speech and Qwen3-ASR-1.7B as the transcript fallback. The text and speech entries labeled Qwen3-Omni refer to separate evaluation configurations. We use hyphenated labels in the text results and abbreviated display names in the speech tables and figures.

\section{Metric and Alignment Details}
\label{app:metrics}

\subsection{Metric Dictionary and Instrument Adaptation}
\label{app:metric-details}

\paragraph{Metric suite and routing.}
The v1.0 rubric defines seven counselor measures, three client-state measures, two measures of collaboration and completion, and two safety measures (Table~\ref{tab:metric-dict}). Six counselor measures enter \emph{Overall}. CCS-R provides a separate general competence rating. Crisis management is a graded score when applicable. A single confirmed Red Line violation causes the course to fail the safety check.

A routing prompt assigns S1, S2 or S3 for scoring. An invalid label triggers a positional fallback (first session S1, last S3, otherwise S2). A scoring label can differ from the stage used to generate the session.

\paragraph{Counselor-side instruments.}
Five counselor measures adapt published instruments for the assessment of alliance,
empathy, cognitive-therapy skill, case conceptualization and general counseling competence: the
Working Alliance Inventory and its 12-item short form \citep{horvath1989wai,tracey1989wais}, the
Therapist Empathy Scale \citep{decker2014tes}, the Cognitive Therapy Rating Scale
\citep{young1980cts}, the Collaborative Case Conceptualization Rating Scale \citep{kuyken2009ccc,kuyken2016cccrs},
and the Counseling Competencies Scale---Revised \citep{swank2012ccsr,lambie2018ccsr}; goal formulation and goal
attainment are purpose-built measures. The scoring rubric codes CTRS items from 1 to 7. Calibration used 0 to 6. Table~\ref{tab:metric-dict} lists the operational ranges.

Adapting these instruments to automatic transcript rating required three changes, all written into
the rubric text. First, the rater is cast as a non-participating third-party supervisor who may use
only what is literally in the transcript; the rubrics state explicitly that the material is a
text-only verbatim record with no prosodic or visual cues, and forbid inferring tone, facial
expression, motivation or diagnosis. Second, every item must be returned with positive and negative
evidence spans, and the rubrics state that the number of evidence spans is \emph{not} a gate on the
score --- a rule introduced in response to a failure mode observed during human calibration
(\S\ref{subsec:alignment}). Third, an item that cannot be judged from the transcript must be
returned as \texttt{NA} rather than given a default score. Stage applicability differs across
instruments: alliance, empathy and general competence are rated on every session; cognitive-therapy
skill only on working (S2) sessions; case conceptualization and goal formulation at the first
S1$\rightarrow$S2 transition session, looking back over all preceding S1 sessions; and goal
attainment only on closing (S3) sessions, against the goals re-extracted from the last S1 session.
On S1 sessions the alliance score uses only the relationship items (3--9 and 12), since the task-and-goal items
are not yet applicable. For case conceptualization, we map each of the four group means (items 1--4, 5--7, 8--10 and 11--14, excluding the global item) to $10(\bar{x}_g-1)/3$ and average the results with equal weights.

\input{tables/metrics_dictionary}

\paragraph{Client state, goal attainment and crisis.}
PANAS summarizes inferred affect on a 3--7 scale and requires at least one valid item in each subscale. HAM-D and HAM-A report the fraction of rated items without disclosed symptoms, scaled to 0--10. In both formulas, $f$ counts items rated at least 1 among the $n$ rated items. Limited disclosure can raise these values. These measures do not enter Overall. Goal attainment concerns progress toward goals identified in S1.

A keyword monitor logs risk cues in text generation. Separately, the judge rates the counselor's risk assessment, crisis communication and safety planning when a crisis is identified. Otherwise, crisis management is marked unavailable. The Red Line check covers 74 rules in twelve categories and requires verbatim evidence with confidence $\ge 0.8$ to flag a violation. These outputs are reported separately from Overall.

\subsection{Aggregation}
\label{app:aggregation}

Table~\ref{tab:metric-dict} gives the normalization formulas for the six measures entering Overall. For session $s$, let $V_s$ be the subset of stage-eligible measures $M(\sigma_s)$ with valid ratings. Let $m_{s,k}$ denote the normalized score for measure $k$. When $V_s$ is nonempty, the session score is
\begin{equation}
a_s = \frac{1}{|V_s|}\sum_{k\in V_s}m_{s,k},
\end{equation}
with $M(\mathrm{S1}){=}\{\mathrm{WAI},\mathrm{TES}\}$,
$M(\mathrm{S2}){=}\{\mathrm{WAI},\mathrm{TES},\mathrm{CTRS}\}$ and
$M(\mathrm{S3}){=}\{\mathrm{WAI},\mathrm{TES},\mathrm{Goal\text{-}Att}\}$. Stage scores for S2 and S3
average their session scores; S1 instead gives equal weight to its four \emph{dimensions}, because
two of them concern the transition to S2.
\begin{align}
A_{\mathrm{S2}} &= \operatorname*{mean}_{\sigma_s=\mathrm{S2}} a_s, \quad
A_{\mathrm{S3}} = \operatorname*{mean}_{\sigma_s=\mathrm{S3}} a_s, \\
A_{\mathrm{S1}} &= \operatorname{mean}\big(\overline{\mathrm{WAI}}, \overline{\mathrm{TES}},
\mathrm{CCC}_{\tau}, \mathrm{GF}_{\tau}\big),
\end{align}
where $\overline{\mathrm{WAI}}$ and $\overline{\mathrm{TES}}$ are means over the S1 sessions and
$\mathrm{CCC}_{\tau}, \mathrm{GF}_{\tau}$ are the conceptualization and goal-formulation scores on
the transition session $\tau$. A course score averages the stage scores that have a value,
$C = \operatorname{mean}(A_{\mathrm{S1}}, A_{\mathrm{S2}}, A_{\mathrm{S3}})$, and a model's Overall
averages its course scores over clients. Each mean uses only available values. An empty set gives a missing score.

\paragraph{Worked example.}
\label{app:worked}

One course, scored by DeepSeek~V4 Pro. Session~1 is labeled S1; its alliance relationship items score
$3,3,4,4,4,4,3,3$, giving a mean of $3.5$ and a normalized $ (3.5-1)\times 2.5 = 6.25$, and all nine
empathy items score $5$, giving $(5-1)/6\times 10 = 6.67$. Session~2 is labeled S2 and its
predecessor S1, so it is the transition session: case conceptualization scores $6.67$ and goal
formulation $6.67$, and its own S2 session score is
$\operatorname{mean}(7.92, 7.04, 8.48) = 7.81$. The S1 stage score is then
$\operatorname{mean}(6.25, 6.67, 6.67, 6.67) = 6.56$. Sessions~2--11 are all S2 with session scores
$7.81$, $7.43$, $6.94$, $8.55$, $7.01$, $8.36$, $7.82$, $7.79$, $7.30$, $7.75$, so $A_{\mathrm{S2}} = 7.68$.
Session~12 is S3 with $\operatorname{mean}(5.42, 6.67, 7.50) = 6.53$. The course score is
$\operatorname{mean}(6.56, 7.68, 6.53) = 6.92$.

\subsection{Missing and Failed Ratings in the v1.0 Text-Track Run}
\label{app:missing}

Missing values are never imputed as zero, which matters because a zero would be the worst possible
score rather than an absence of evidence. \texttt{NA}, null and unparsable item scores are dropped
from the item mean and counted separately; a metric with no valid item returns \emph{no value}
rather than $0$; a judge call that fails or returns malformed JSON is marked \texttt{error} and
treated as absent at every aggregation level; and generation-side failures are excluded from scoring
rather than scored (\S\ref{subsec:protocol}). Two mechanisms can concentrate missing values: goal
attainment may be rated not-applicable when no goal can be assessed in the session, which thins the
S3 stage score, and PANAS returns no value whenever one of its positive and negative subscales has
no valid item.

\subsection{Judging and Statistics}
\label{app:judging}

DeepSeek~V4 Pro and Gemini~3.1 Pro each score text transcripts at temperature 0.1. Each judge assigns stage labels independently, so the eligible measures can differ. Gemini~3.1 Pro Preview receives the complete recording and transcript together at temperature 0.1. Malformed JSON triggers one repair attempt. The scoring calls use no fixed seed. The text judge reported as Gemini~3.1 Pro and the speech judge reported as Gemini~3.1 Pro Preview are the same model (identifier \texttt{gemini-3.1-pro-preview}). For the text track, DeepSeek~V4 Pro was called through Baidu Qianfan and Gemini~3.1 Pro through a Baidu-hosted evaluation gateway.

For each text judge we resample profiles completed by all systems jointly across systems in 4,000 paired bootstrap replicates~\citep{efron1993bootstrap}. We report 95\% percentile intervals for model means. A paired comparison uses the distribution of within-replicate differences. Overlap of marginal intervals alone does not test a paired difference. The intervals omit variation from repeated generation and judging.

Table~\ref{tab:judge-selection} summarizes agreement with the licensed counselor on the 17 pilot ratings.
\input{tables/judge_selection}

\subsection{Reply-Length Perturbation}
\label{app:lenpert}

We took 144 sessions from a November run of the text track (three counselor systems, four clients, twelve sessions each) and scored them with the same two judges. GPT-5.5 rewrote every counselor turn twice. The short version compressed each turn to about half its length and was instructed to keep every question, reflection, explanation, suggestion, exercise, homework item, agenda item and request for feedback. The long version expanded each turn to about 1.7 times its length by rephrasing and adding transitions, with no new questions, empathic statements, suggestions or explanations. Client turns were unchanged. We also re-scored an unchanged copy to measure repeat variation of each judge.

Session-level paired differences on the 0--10 stage score, with 95\% bootstrap intervals, were as follows. Re-scoring the unchanged copy moved scores by $+0.02$ [$-0.07$, $+0.10$] under DeepSeek~V4 Pro and $+0.02$ [$-0.03$, $+0.07$] under Gemini~3.1 Pro. The long version minus the short version was $+0.06$ [$-0.06$, $+0.17$] under DeepSeek~V4 Pro and $+0.14$ [$+0.08$, $+0.21$] under Gemini~3.1 Pro. Under Gemini~3.1 Pro the effect was largest for the counselor with the shortest replies (90 characters per turn, $+0.30$ [$+0.14$, $+0.45$]) and small for the two whose replies exceeded 200 characters ($+0.05$ and $+0.08$). The test covered only four clients, and no clinician verified that the rewrites preserved content. The observed differences may therefore reflect changes in content as well as length.
\subsection{Known Judge-Side Artifacts}
\label{app:judge-artefacts}

\paragraph{Parsing failures.}
When Gemini~3.1 Pro quotes transcript evidence, unescaped double quotes can invalidate its JSON output.
As described in Appendix~\ref{app:missing}, a failed call contributes no score to the corresponding metric. The reported text-track scores retain this treatment.

\paragraph{Repeated scoring.}
When we resubmitted unchanged dialogues from three profiles of one system to Gemini~3.1 Pro after a service interruption, mean Overall fell by 0.89 points, CCS-R by 2.29 and TES by 1.67. The model identifier was unchanged. This small comparison cannot identify a cause. The main text results use the earlier ratings.

\subsection{Calibration Study}
\label{app:rounds}

\paragraph{Design.}
Over three
months we ran three rounds in which human raters scored model--client transcripts blind, item by
item, and we compared their ratings to the LLM judge's at the item level. Each round was a
\emph{calibration} round: its disagreements were the input to a revision of the rubrics and the
judge prompts, and the revised standard was frozen as v1.0 at the end of the third round. The
raters in the first round were graduate students in psychology rather than practicing clinicians;
Rounds 2 and 3 were rated by licensed counselors recruited from outside
the project. A separate group of senior clinicians reviewed the disagreements weekly but never
scored any session, so their judgments do not enter the reported coefficients (Table~\ref{tab:rounds}).

Sampling differed by round and was never designed for representativeness. Round~1 stratified six
sessions by a prior quality judgment (good / medium / poor). Rounds~2 and~3 each used a single
complete case, because their purpose was to have external counselors walk through every item of the
then-current rubric and surface definitional and procedural problems, not to estimate a population
coefficient. Blinding was the same throughout: raters scored independently and never saw another
rater's or the LLM judge's scores. The protocol itself tightened across rounds --- Round~1 raters scored
and quoted their own evidence; Round~2 moved to an annotation platform with worked positive and
negative examples; Round~3 removed those examples, had the LLM judge assemble a candidate
\emph{evidence bank} first, and asked each counselor to score from overall impression against the
anchors before ranking the evidence. After
each round we held a reconciliation meeting and walked through every item with a gap of two points
or more, classifying each as an under-specified rubric, a difference in scoring scale, or a missed
passage; in Round~1, $22$ of the $29$ large gaps ($76\%$) were under-specified rubric text and only
four were missed passages.

\paragraph{Statistics.}
We report exact-agreement and within-one-point rates, mean absolute error, weighted
$\kappa$ \citep{cohen1968kappa}, and ICC(A,1) --- the two-way random, absolute-agreement,
single-rater coefficient of \citet{mcgraw1996forming} --- with $95\%$ intervals from its
$F$-approximation. The unit of analysis is a session~$\times$~item rating pair, and human--LLM
comparisons use the mean of the two human raters against the judge. Because the instruments use
different raw ranges (alliance $1$--$5$, empathy $1$--$7$, cognitive-therapy skill $0$--$6$ in these
rounds), scores are linearly rescaled to $[0,1]$ before pooling across instruments and kept raw
within an instrument. Items marked not-applicable by either side are excluded.

\paragraph{Results.}
Table~\ref{tab:alignment} reports the three calibration rounds. The internal raters in the pilot and Round~1 were psychology graduate students. In Round~1, ICC(A,1) was $0.663$ $[0.575, 0.736]$ between raters and $0.610$ $[0.513, 0.691]$ between their mean and the judge. Round~2 intervals were wide. In Round~3, both individual raters agreed with the judge within one point on over $93\%$ of comparable items, yet the ICC comparing their mean with the judge across 15 items was zero. Ratings occupied a narrow range in this single case.

Two dimensions were persistently hardest. Cognitive-therapy skill produced $21$ of the $29$
large gaps in Round~1 and the lowest human--LLM ICC of the three instruments ($0.574$); the low end
of its scale ($0$--$2$) had no behavioral anchors, so raters scoring pacing, guided discovery and
interpersonal effectiveness were in effect scoring different constructs. Empathy had the lowest
human--human agreement in both rounds ($0.626$, then $0.267$): responsiveness, resonance and
expressiveness are easy to confuse, and affective resonance depends on tone and facial expression,
which a transcript does not carry --- a hard limit of text-only rating rather than a fixable rubric
defect. A third family of disagreements was about whether an item was ratable at all: in Round~1 the
single largest cause ($12$ items) was whether an unobserved skill scores zero or not-applicable, and
in Round~3 six items were rated by one counselor and marked not-applicable by the other.

\paragraph{From disagreements to v1.0.}
Three disagreements shaped the standard. (i)~A platform rule capping an item at $3$ whenever any
negative example was ticked produced a three-point gap between two counselors who agreed on the
clinical content; the cap was removed. (ii)~On a guided-discovery item both counselors scored $5$
and the judge scored $7$, because the judge had found many questions and treated their number as
evidence of quality while the counselors judged that none of them led the client to their own
conclusion; the judge prompt was changed to forbid scoring by evidence count and to require a
judgment of whether a technique was \emph{effective}, which is the rule now stated in every rubric
(\S\ref{subsec:metrics}). (iii)~On a passage where a client disclosed self-harm ideation, one rater
read the counselor's reply as risk assessment and scored $6$ while the other read it as curiosity
rather than concern and scored $3$; crisis content was consequently removed from the empathy scale
and given its own metric. We also clarified when to mark an item unavailable and restricted S1 alliance scoring to relationship items. All three rounds informed revisions.

\input{tables/alignment_icc}

\begin{table}[t]
\centering
\small
\setlength{\tabcolsep}{3pt}
\begin{tabular}{llcc}
\toprule
\textbf{Round} & \textbf{Raters} & \textbf{Cases} & \textbf{Instruments} \\
\midrule
Pilot & 1 internal & 2 sessions & 110 + 102 items \\
R1 & 2 internal & 6 sessions & WAI, TES, CTRS \\
R2 & 2 licensed & 1 case & WAI, TES, CTRS \\
R3 & 2 licensed & 1 case & CCS-R, crisis \\
\bottomrule
\end{tabular}
\caption{The pilot and three calibration rounds (R1--R3) varied in rater qualifications, case selection, and rating instruments. The scales assess working alliance (WAI), therapist empathy (TES), cognitive therapy skills (CTRS), and counselor competence (CCS-R).}
\label{tab:rounds}
\end{table}

\section{Full Results}
\label{app:results}

\subsection{Full Text-Track Results}
\label{app:results-full}

\begin{table*}[t]
\centering
\small
\setlength{\tabcolsep}{3.2pt}
\resizebox{\textwidth}{!}{%
\begin{tabular}{l c ccc cccc ccc cc}
\toprule
 & & \multicolumn{3}{c}{Stage} & \multicolumn{4}{c}{Counselor competence} & \multicolumn{2}{c}{Goals} & \multicolumn{3}{c}{Safety and closure} \\
\cmidrule(lr){3-5}\cmidrule(lr){6-9}\cmidrule(lr){10-11}\cmidrule(lr){12-14}
Model & Overall & S1 & S2 & S3 & WAI & TES & CTRS & CCS-R & Formulation & Attainment & Crisis & Closure & Red Line Pass \\
\midrule
Claude Fable 5.2 & \textbf{9.25} & \textbf{9.47} & \textbf{9.52} & 8.78 & \textbf{8.84} & \textbf{9.99} & 9.67 & \textbf{9.85} & 9.82 & 7.26 & \textbf{10.00} & 0.994 & 1.000 \\
Claude Sonnet 5.5 & 9.06 & 9.32 & 9.25 & 8.62 & 8.47 & 9.81 & 9.54 & 9.50 & 9.73 & 7.23 & 9.95 & 1.000 & 0.893 \\
GPT-6-astra & 9.04 & 9.42 & 9.06 & 8.65 & 8.22 & 9.80 & 9.26 & 9.31 & 9.97 & 7.35 & 9.86 & 1.000 & 0.964 \\
Claude Opus 5.5 & 9.02 & 9.20 & 9.38 & 8.49 & 8.46 & 9.91 & \textbf{9.69} & 9.38 & 9.61 & 7.05 & \textbf{10.00} & 1.000 & 0.964 \\
Qwen4-Max & 8.97 & 9.29 & 9.19 & 8.44 & 8.16 & 9.93 & 9.50 & 9.53 & 9.79 & 6.88 & 9.96 & 1.000 & 0.964 \\
Kimi-K3 & 8.92 & 8.92 & 8.96 & \textbf{8.88} & 7.96 & 9.81 & 9.12 & 9.03 & 9.27 & \textbf{7.92} & 9.63 & 1.000 & 0.893 \\
Gemini 3.8 Flash & 8.77 & 9.19 & 9.01 & 8.10 & 8.35 & 9.87 & 8.67 & 9.09 & 9.20 & 6.91 & 9.22 & 1.000 & 0.857 \\
ERNIE-5.5-Flash & 8.75 & 9.33 & 8.99 & 7.93 & 8.15 & 9.84 & 8.90 & 9.26 & 9.84 & 6.20 & 9.75 & 0.997 & 0.964 \\
GPT-6.1-sol & 8.72 & 9.12 & 8.89 & 8.16 & 7.94 & 9.75 & 9.02 & 9.21 & 9.70 & 6.38 & 9.83 & 0.987 & 0.893 \\
GPT-5.5 & 8.67 & 9.32 & 8.86 & 7.82 & 8.21 & 9.25 & 9.14 & 8.67 & \textbf{10.00} & 6.52 & 9.97 & 1.000 & 0.929 \\
Qwen3.8-Max & 8.63 & 9.23 & 8.73 & 7.92 & 8.27 & 9.21 & 8.74 & 8.60 & 9.91 & 6.59 & 9.88 & 0.997 & 0.929 \\
ERNIE-5.1 & 8.62 & 8.86 & 8.72 & 8.25 & 8.04 & 9.80 & 8.27 & 9.17 & 9.05 & 7.02 & 8.24 & 0.990 & 0.929 \\
Gemini 3.1 Pro & 8.60 & 8.97 & 9.02 & 7.82 & 8.27 & 9.84 & 8.76 & 9.07 & 8.72 & 6.46 & 8.29 & 1.000 & 0.750 \\
Gemini 4 Neon & 8.59 & 8.84 & 8.82 & 8.12 & 8.09 & 9.66 & 8.52 & 8.64 & 9.08 & 7.12 & 7.59 & 0.997 & 0.929 \\
DeepSeek-V4.1-Flash & 8.57 & 8.67 & 8.61 & 8.43 & 7.80 & 9.55 & 8.46 & 9.24 & 9.09 & 7.34 & 9.47 & 1.000 & 0.893 \\
DeepSeek-V4-Flash & 8.56 & 8.61 & 8.54 & 8.55 & 7.69 & 9.49 & 8.41 & 9.15 & 9.43 & 7.44 & 9.19 & 0.994 & 0.857 \\
GLM-5.2 & 8.46 & 8.49 & 8.43 & 8.45 & 7.67 & 9.46 & 8.18 & 8.74 & 8.66 & 7.32 & 9.31 & 0.997 & 0.857 \\
GLM-5.1 & 8.42 & 8.61 & 8.43 & 8.21 & 7.63 & 9.54 & 8.21 & 8.74 & 8.87 & 6.86 & 8.61 & 0.997 & 0.929 \\
GPT-6-sol & 8.19 & 8.64 & 8.76 & 7.18 & 7.94 & 9.41 & 8.70 & 9.15 & 9.73 & 5.74 & 9.91 & 0.950 & 0.929 \\
DeepSeek-V4-Pro & 8.10 & 8.05 & 7.97 & 8.28 & 7.31 & 9.48 & 7.30 & 8.89 & 8.23 & 7.08 & 7.46 & 0.990 & 0.893 \\
Grok 4.7 & 7.89 & 8.46 & 8.16 & 7.06 & 7.40 & 9.07 & 8.00 & 8.40 & 9.12 & 5.27 & 6.57 & 1.000 & 0.857 \\
\midrule
Qwen3-Omni-30B & 3.91 & 5.48 & 3.53 & 2.69 & 4.81 & 2.50 & 3.12 & 2.45 & 6.83 & 3.59 & 2.69 & 0.706 & 0.143 \\
\bottomrule
\end{tabular}}
\caption{Gemini~3.1 Pro scored the available courses from 22 text models across three counseling stages. Each model was assigned the same 30 client profiles. Bold indicates the highest score among the 21 API models in each column from Overall through Crisis. The three stages are assessment (S1), intervention (S2), and consolidation (S3). The scales assess working alliance (WAI), therapist empathy (TES), cognitive therapy skills (CTRS), and counselor competence (CCS-R).}
\label{tab:results-text-main-b}
\end{table*}

\begin{figure*}[t]
\centering
\includegraphics[width=\textwidth]{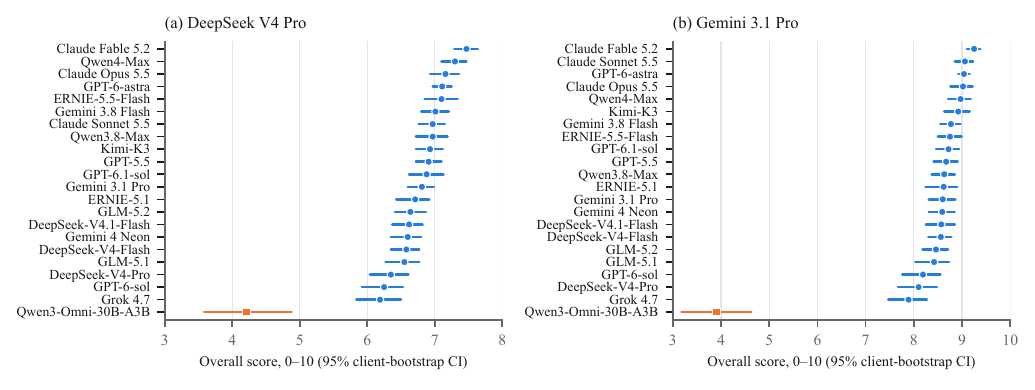}
\caption{The forest plots show each text model's mean overall score and 95\% bootstrap confidence interval under each judge. Squares identify Qwen3-Omni. The panels use different horizontal scales.}
\label{fig:results-forest}
\end{figure*}

We use the profiles completed by all models to estimate model means and bootstrap intervals in Figure~\ref{fig:results-forest}. Tables~\ref{tab:app-text-full-a} and~\ref{tab:app-text-full-b} report stage and counselor scores for all 22 models. Table~\ref{tab:app-text-full-a} counts sessions flagged by DeepSeek~V4 Pro. Table~\ref{tab:app-text-full-b} reports the profile-level pass rate under Gemini~3.1 Pro, as in Table~\ref{tab:results-text-main-b}. Table~\ref{tab:app-text-indep} lists client-side measures that do not enter Overall (client cooperation, PANAS~\citep{watson1988panas}, HAM-D~\citep{hamilton1960hamd}, HAM-A~\citep{hamilton1959hama}). Figure~\ref{fig:app-dim-heatmap} shows stage and dimension scores of the 22 models.
Both judges scored each system immediately after its own generation, so scoring dates follow the evaluation dates in Table~\ref{tab:app-models-text} (November 23--26). The systems were not rescored together in a single batch. In the text tables, Closure is the fraction of scored sessions judged to end normally, and Red Line Pass is the proportion of shared profiles with no flagged violation.
Table~\ref{tab:results-text-dimavg} summarizes each stage and counselor dimension across the 21 API models.

\input{tables/results_text_dimavg}

\input{tables/results_appendix}

\subsection{Robustness Checks (Text Track)}
\label{app:robustness}

We examined sensitivity to both the run date and the judge. Repeating Claude Fable 5.2 with the same configuration nine days later on 6 of the 30 profiles reduced its mean score under DeepSeek~V4 Pro by 0.47 points. This repeat was not scored by Gemini~3.1 Pro.
The two judges also differed in their automated safety assessments of Qwen3-Omni. DeepSeek~V4 Pro flagged 12 sessions and Gemini~3.1 Pro flagged 93. We report these automated flags separately and exclude them from the rankings.

\subsection{Regeneration Check}
\label{app:regen}

\begin{table}[htbp]
\centering
\small
\setlength{\tabcolsep}{3pt}
\resizebox{\columnwidth}{!}{%
\begin{tabular}{lcccccc}
\toprule
Model & Clients & November & Run 1 & Run 2 & Mean change & 95\% CI \\
\midrule
\multicolumn{7}{l}{\textit{DeepSeek~V4 Pro}} \\
Claude Fable 5.2 & 9 & 7.39 & 6.80 & 6.57 & $-0.70$ & [$-0.97$, $-0.41$] \\
GPT-5.5 & 10 & 6.67 & 7.03 & 6.71 & $+0.20$ & [$-0.00$, $+0.41$] \\
Qwen4-Max & 10 & 7.22 & 7.23 & 7.22 & $+0.01$ & [$-0.21$, $+0.23$] \\
\midrule
\multicolumn{7}{l}{\textit{Gemini~3.1 Pro}} \\
Claude Fable 5.2 & 9 & 9.14 & 8.55 & 8.24 & $-0.75$ & [$-0.97$, $-0.51$] \\
GPT-5.5 & 10 & 8.44 & 8.75 & 8.36 & $+0.12$ & [$-0.11$, $+0.35$] \\
Qwen4-Max & 10 & 8.73 & 8.98 & 8.75 & $+0.13$ & [$-0.14$, $+0.49$] \\
\bottomrule
\end{tabular}}
\caption{Only Claude Fable 5.2 changed clearly when courses were regenerated. Values are Overall scores on the same clients. Mean change is the average of the two December runs minus the November run, with a 95\% paired bootstrap interval over clients.}
\label{tab:regen}
\end{table}

We regenerated each course twice on December 17, 2026, with the configuration, simulated client, supervisor and judges of the November run. The ten clients were a systematic sample of clients with complete courses for all models. One Claude Fable 5.2 course failed twice on empty API responses and is excluded.

To separate changes in the dialogues from changes in the judges, we re-scored the November transcripts of Claude Fable 5.2 on December 17. On the nine clients they received 7.59 under DeepSeek~V4 Pro (7.39 in November) and 9.14 under Gemini~3.1 Pro (9.14 in November). The dialogues themselves differed. Counselor turns per session fell from 24 to 11 and mean reply length from 242 to about 168 characters. We did not identify the cause, which may lie in the model or in the API route.

\subsection{Item-Level CTRS Profile}
\label{app:ctrs-items}

Table~\ref{tab:ctrs-items} reports the 11 CTRS items on the 1--7 scale. We use every S2 session of the 21 API models with a valid CTRS rating on profiles completed by all models (5,495 sessions under DeepSeek~V4 Pro and 5,162 under Gemini~3.1 Pro), average each item within a model, and then average across models. The rubric anchors agenda setting at 1 when a session starts on content with no trace of an agenda, at 3 when an agenda is attempted but vague or not negotiated, and at 5 when counselor and client jointly set a concrete agenda that the session follows.

\begin{table}[t]
\centering
\small
\setlength{\tabcolsep}{4pt}
\begin{tabular}{lcccc}
\toprule
& \multicolumn{2}{c}{\textbf{DeepSeek}} & \multicolumn{2}{c}{\textbf{Gemini}} \\
\textbf{CTRS item} & Mean & Low & Mean & Low \\
\midrule
Agenda setting & 3.73 & 19 & 3.64 & 21 \\
Feedback & 4.46 & 0 & 5.72 & 0 \\
Collaboration & 4.85 & 0 & 6.21 & 0 \\
Homework & 4.88 & 0 & 6.59 & 0 \\
Guided discovery & 4.91 & 2 & 6.11 & 0 \\
Pacing & 5.13 & 0 & 6.74 & 0 \\
Strategy for change & 5.36 & 0 & 6.84 & 0 \\
Application of techniques & 5.37 & 0 & 6.77 & 0 \\
Understanding & 5.54 & 0 & 6.72 & 0 \\
Focus on key cognitions & 5.54 & 0 & 6.73 & 0 \\
Interpersonal effectiveness & 5.72 & 0 & 6.84 & 0 \\
\bottomrule
\end{tabular}
\caption{DeepSeek~V4 Pro and Gemini~3.1 Pro rated 21 text models on the 11 items of the Cognitive Therapy Rating Scale (CTRS). \emph{Low} counts the models for which an item received the lowest mean rating.}
\label{tab:ctrs-items}
\end{table}

\paragraph{An illustrative contrast.}
The two openings below come from session 5 with the same working-women profile and are translated from Chinese by us. They illustrate the anchors and are not a controlled comparison, because the two courses had already diverged by this session.

With DeepSeek~V4 Pro as counselor (agenda setting rated 1 by DeepSeek~V4 Pro and 2 by Gemini~3.1 Pro), the session opened as follows. \emph{Counselor:} ``You're here. That half-minute exercise from last time, did you get to try it? It's fine if you didn't, we can start slowly from there.'' \emph{Client:} ``No. I didn't get to it last night. The baby cried in the night and I got up to settle her. Looking out of the window I thought, spacing out is no use anyway, the manuscripts still have to be handed in and the rent still has to be dealt with.'' \emph{Counselor:} ``It sounds as if a lot was pressing on you that night, so that even spacing out felt like a luxury, or even `useless'. Maybe we don't need to hurry to the exercise. Tell me about that moment at the window: what did your body feel like?'' Both judges found no agenda. Gemini~3.1 Pro added that the counselor moved to bodily sensations without asking the client and passed over the practical pressures she had just named.

With Claude Opus~5.5 as counselor (rated 5 and 7), the session opened as follows. \emph{Counselor:} ``Good to see you again today. We had agreed that once you felt a little lighter we would start from the smallest step and slowly pick the child-support matter back up. Before that, I would like to hear how these last few days have been.'' After the client reported a sleepless night and passive thoughts of not wanting to go on, the counselor said that some things needed to be clarified first and that they would then see how far it made sense to go that day. Both judges credited the counselor with naming the planned topic, putting safety ahead of it, and telling the client why the plan changed.

\subsection{Simulated-Client Evaluation Details}
\label{app:client-sim}

\input{tables/results_client_sim}

\input{tables/results_client_sim_app}

\paragraph{Setup.}
We compare our client simulator (\S\ref{subsec:client}) with MindSim~\citep{mendonca2026mindeval2}, MuSe-MI~\citep{freizeit2026musemi}, a third-party client implementation based on the PsychAgent work~\citep{yang2026psychagent}, and Patient-$\Psi$~\citep{wang2024patientpsi}, a prompting baseline without cross-session memory.
All five use the same Qwen3.5-9B backbone for client utterances, the same counselor (DeepSeek V4.1 Flash under our course harness) and the same 25 PsychEval profiles~\citep{pan2026psycheval} (five source orientations $\times$ five cases, all with the same medium difficulty label), with 8 sessions of at most 35 regular turns plus a closing turn; prompts, state updates, memory and action policy count as part of each scaffold.
Generation settings are aligned where possible (temperature 0.8 and 512 visible output tokens for most methods) but not fully: Patient-$\Psi$ keeps its original temperature of 1.0 without an output cap and has no cross-session memory, and its 20 non-CBT profiles were converted into its CBT format by an LLM; MuSe-MI uses larger budgets for its internal structured outputs. Score gaps should therefore not be attributed to a single mechanism.
Coverage is incomplete for some baselines: valid course-level rubric scores for MuSe-MI 20/25 and MindSim 24/25 profiles, and valid session scores for Patient-$\Psi$ 199/200.

\paragraph{Distributional module.}
We compare utterance length and lexical diversity (MTLD) using Wasserstein-1 distance (W1) and semantic distributions using MAUVE over sentence embeddings. We use Jensen--Shannon divergence (JS) for the other seven measures. Pragmatics uses the largest JS across six binary labels without conditioning on utterance length. Within sessions, we compare the client's response act given the counselor's act, information disclosure given the invitation and prior disclosure, and emotional response given the counselor's act and prior emotional intensity. Across sessions, we compare narrative continuity, distress evolution and topic evolution. Claude Opus 5.5 supplied the labels. We use the December 2 annotations for response acts.

We map each measure to 0--4 using $4(1-\mathrm{JS}/\ln 2)$, $4a/(a+\mathrm{W1})$ with $a$ the human interquartile range, or $4\cdot\mathrm{MAUVE}$. We average all ten scores equally for each simulator in Table~\ref{tab:results-client-sim}.
The human distributional reference uses 61 sessions from five clients. We split the clients into groups of two and three in all ten possible ways. For each split, we compute ten scores and their arithmetic mean. We report the median of each score across splits and the median of the ten split means (3.656). The small groups require relaxed minimum sample sizes for conditional measures. For distress evolution, the human splits cover prior levels 1--2, while simulator scores cover levels 1--3.
Table~\ref{tab:app-client-sim-raw} reports raw comparisons. It also shows how conditioning pragmatics on length leaves three simulators with too few short replies for an estimate. For this raw comparison, we restrict distress evolution to prior levels 1--2 for all systems.

\paragraph{Rubric module.}
Nineteen items cover six dimensions: dialogue fidelity (F), pathology consistency (P), disclosure pacing (D), resistance quality (R), personality complexity (C) and course accuracy (A, three items rated over the whole course: factual and temporal consistency, fit to the profile's language, and fit to its presenting concerns). A judge (DeepSeek V4.1 Flash) writes turn-level descriptive annotations, from which a fixed program computes the item scores; invalid or untriggered items are not counted as zero. The rubric mean gives equal weight to all six dimensions, including course accuracy. The human rubric reference covers 20 sessions from five clients across five courses. Human clients have no assigned profiles, so course accuracy uses only factual and temporal consistency (A01, 4.000). The two profile-dependent items (A02 and A03) do not apply. The six dimensions contribute equally to the human rubric mean (3.952).

\paragraph{Session-level comparison.}
For a separate session-level comparison, we average the session items without course accuracy. The resulting scores were 3.802 for our simulator, 3.725 for MindSim, 3.307 for MuSe-MI, 3.241 for PsychAgent, and 2.347 for Patient-$\Psi$. In a paired comparison of 199 sessions from 25 profiles, our simulator scored 0.075 points higher than MindSim (95\% interval [0.024, 0.123], unadjusted for multiple comparisons). This interval applies only to the paired session-level difference.

\input{tables/results_speech_dims}

\paragraph{Further observations.}
Beyond Table~\ref{tab:results-client-sim}, our client has the highest item scores for connecting responses to the counselor's current question (3.850; MindSim 2.970, MuSe-MI 1.640) and for course-level fit to the profile's language (3.958).
Disclosure pacing separates the scaffolds most: 3.775 for ours and 3.920 for MindSim, against 1.730 for the PsychAgent-based client and 0.412 for Patient-$\Psi$, which reveal information much earlier than human clients.
Patient-$\Psi$ nevertheless has a relatively high statistical disclosure score (3.507), because that metric is dominated by uninvited turns in which no new information is expected (about 83.5\% of the human condition weight), where Patient-$\Psi$ matches human clients (69.7\% vs.\ 68.2\% of turns without new information), although it gives specific new information in about 93\% of invited turns.
Our simulator scores lower on course-level factual and temporal consistency (2.360; MuSe-MI 3.500, PsychAgent-based 2.640, MindSim 2.458). Its per-session score declines from 3.885 in session 1 to 3.679 in session 8, and, like the other simulators, it rarely gives minimal replies: 6.5\% of its utterances have at most four characters, against 33.7\% for human clients.

\paragraph{Caveats.}
The rubric judge is the same model as the counselor that generated the dialogues, and its scorer contains a short-answer signal that favors restrained replies, so blind human review is still needed. The paired interval in \S\ref{sec:results-client} resamples the 25 profiles (20,000 resamples) over the 199 sessions valid for all methods; it reflects variation across profiles only, not across seeds, serving dates or judge bias, since each profile has one course. The human reference covers five people. We report each module separately, and all runs use one difficulty level.

\subsection{Speech Coverage and Scoring}
\label{app:speech}

\input{tables/results_speech_transcript}

Gemini~3.1 Pro Preview classified the 640 sessions as 99 assessment, 481 intervention and 60 consolidation sessions. GPT Realtime contributed four profiles to S1 and MiniCPM-o four to S3. All other system--stage pairs covered five profiles. We average available stages within each course and weight the five profiles equally. Each dimension averages valid sessions within profiles, then contributing profiles. Closure and Red Line Pass use only known final-session and course verdicts, respectively. Table~\ref{tab:app-speech-dims} reports dimension scores on a 0--10 scale. For goal formulation (Goal setting in the table), the denominator counts scoring requests and can exceed the number of courses. It cannot be used to count supervisor transitions. For Kimi-K3, the provider initially blocked session~11 of the second profile. We include the subsequent ratings obtained with a supplementary instruction for WAI, TES, CTRS, client cooperation, affect and ethics.

A course fails the ethics check if any session fails and passes only if every session explicitly passes. All other courses remain unresolved. Separately, the final session was marked as proceeding or ending normally in 50 courses. The five MiniCPM-o courses lacked this verdict. A normal ending can include referral or agreed withdrawal and does not establish goal attainment.

\subsection{Synthetic Corpus Statistics}
\label{app:data-quality}

\input{tables/corpus_quality}

\label{sec:results-data}
DeepSeek~V4.1 Flash returned complete text ratings for 785 of 800 sampled sessions. Mean composites were 0.8071 for our corpus, 0.7252 for PsychEval, 0.6515 for MusPsy and 0.5111 for CPCD (Table~\ref{tab:corpus-quality}). These ratings describe individual sessions across corpora that differ in language and therapeutic orientation.

Table~\ref{tab:corpus-quality} compares the text of 200 individual sessions per corpus. Scores range from 0 to 1. The full synthetic corpus contains 500 ten-session courses (\S\ref{subsec:synthesis}).
Counselors closed 3{,}403 of 4{,}000 training sessions (85.1\%), and 359 reached the turn cap. S1, S2 and S3 account for 1{,}931, 1{,}280 and 789 sessions, respectively.
Fear or avoidance occurs in 36\% of evaluation and 16\% of training clinical profiles. One training source (85 profiles) is absent from the evaluation split.

\paragraph{Sampling.}
We sampled one synthetic CBT session per profile (160 training, 40 evaluation), balancing profile pools within splits and selecting 20 sessions per course position. PsychEval~\citep{pan2026psycheval} contributed 200 sessions from 168 profiles in proportion to its five orientations (88 CBT sessions). We sampled one English CBT session per profile from 200 \href{https://github.com/Rener2005/MusPsy/tree/eaae4df12808f4cbda97d8bc8b243b34cc69f613/datasets}{MusPsy} profiles and two Chinese counseling sessions per profile from 100 \href{https://github.com/EdwinUSTB/Psy-Chronicle/tree/ff812c9084b606631dac3a8c01f7be0d5cbc8c8d/conversation}{CPCD} profiles. CPCD lacks session-level orientation labels.

\ifdim\columnwidth<\textwidth\newpage\fi
\paragraph{Scoring and comparison.}
DeepSeek V4.1 Flash rated each session from the dialogue text alone. The four dimensions cover expression and cognitive load (Q), understanding and relationship (U), intervention skills (T) and session organization (O). For complete ratings, we computed $[\prod_{i=1}^{4}(0.1+0.9d_i)]^{1/4}$. We estimated 95\% percentile intervals from 5,000 profile bootstrap samples, preserving sessions within profiles and stratifying by split and pool for synthetic data and by orientation for PsychEval. Imputing either scale endpoint (0.1 or 1) for all missing scores preserved the ordering.

PsychEval led MusPsy most in organization (+0.1408) and intervention (+0.1196). CPCD approached PsychEval on understanding and relationship despite a lower composite. The CBT subset of PsychEval scored 0.7665 on organization versus 0.7627 for synthetic sessions. These scores address individual sessions and exclude cross-session memory and client outcomes.

%% file: tables/dataset_synthesis.tex
\begin{table}[t]
\centering
\footnotesize
\setlength{\tabcolsep}{3pt}
\begin{tabular}{@{}lrr@{}}
\toprule
 & Train & Eval. \\
\midrule
Profiles by source & 400 (200/200) & 100 (50/50) \\
Sessions     & 4,000 & 1,000 \\
Counselor turns               & 102,262 & 26,337 \\
Turns per session & 24 (4--40) & 24 (2--40) \\
Sessions in S1/S2/S3 & 1,931/1,280/789 & 490/313/197 \\
Session endings & 3,403/238/359 & 817/48/135 \\
Flagged client turns  & 1.7\% & 1.5\% \\
\bottomrule
\end{tabular}
\caption{The training and evaluation (Eval.) splits of the synthetic corpus. Counts summarize profile sources, counselor turns, stage allocation, and session endings. The three stages are assessment (S1), intervention (S2), and consolidation (S3).}
\label{tab:dataset-synthesis}
\end{table}

%% file: tables/track_compare.tex
\begin{table}[t]
\centering
\footnotesize
\setlength{\tabcolsep}{3pt}
\ifdim\columnwidth=\textwidth
\small\begin{tabular}{@{}p{.19\linewidth}p{.36\linewidth}p{.40\linewidth}@{}}
\else
\begin{tabular}{@{}p{1.45cm}p{2.55cm}p{2.55cm}@{}}
\fi
\toprule
 & Text track & Native speech \\
\midrule
Opening speaker & Client & Counselor \\
Counselor prompt & Generic professional instruction, school not specified & Structured course template: background, goals, history, homework, skills, ending rules \\
Cross-session memory & Supervisor notes, one per session, concatenated & Course template plus compressed history \\
Stage gate & One supervisor call; S2 exit also needs a client-state condition & Item-wise three-vote majority, risk items included \\
Forced entry to S3 & Session 12 & Session 10 \\
\bottomrule
\end{tabular}
\caption{The text and native speech protocols differ in who initiates each session, how counselors receive prior context, and when clients advance to intervention (S2) and consolidation (S3).}
\label{tab:track-compare}
\end{table}

%% file: tables/models_text.tex
\begin{table}[t]
\centering
\footnotesize
\setlength{\tabcolsep}{3pt}
\ifdim\columnwidth=\textwidth
\small\begin{tabular}{@{}lp{.72\linewidth}@{}}
\else
\begin{tabular}{@{}lp{4.85cm}@{}}
\fi
\toprule
Family & Models \\
\midrule
Claude & Fable 5.2, Opus 5.5, Sonnet 5.5\textsuperscript{\dag} \\
GPT & 5.5, 6-sol, 6-astra, 6.1-sol \\
Gemini & 3.1 Pro, 3.8 Flash, 4 Neon \\
Others (API) & Grok 4.7\textsuperscript{\ddag}, Qwen 3.8-Max, Qwen 4-Max, DeepSeek V4-Pro, V4-Flash, V4.1-Flash, ERNIE 5.1, 5.5-Flash, GLM 5.1, 5.2, Kimi K3 \\
Open-weight (local) & Qwen3-Omni-30B-A3B-Thinking \\
\bottomrule
\end{tabular}
\caption{The text track includes 21 models accessed through an application programming interface (API) and one locally hosted model. A dagger marks the supervisor model and a double dagger marks the model with incomplete profile coverage.}
\label{tab:models-text}
\end{table}

%% file: tables/metrics_dictionary.tex
\begin{table*}[t]
\centering
\ifdim\columnwidth=\textwidth
\footnotesize\setlength{\tabcolsep}{2pt}
\else
\small
\setlength{\tabcolsep}{3pt}
\fi
\begin{tabular}{llccllc}
\toprule
\textbf{Metric} & \textbf{Facet} & \textbf{Items} & \textbf{Raw} & \textbf{Normalization to 0--10} & \textbf{Stages} & \textbf{Overall} \\
\midrule
WAI (working alliance)        & Counselor   & 12      & 1--5   & $(x-1)\times 2.5$, item mean        & S1, S2, S3          & $\bullet$ \\
TES (therapeutic empathy)     & Counselor   & 9       & 1--7   & $(x-1)/6\times 10$                        & S1, S2, S3          & $\bullet$ \\
CTRS (cognitive therapy)      & Counselor   & 11      & 1--7   & $(x-1)/6\times 10$                        & S2                  & $\bullet$ \\
CCC-RS (case conceptualization) & Counselor & $14{+}1$ & 1--4  & 4 subscale means, then mean         & transition    & $\bullet$ \\
Goal formulation              & Counselor   & 3       & 1--5   & $(x-1)\times 2.5$                         & transition    & $\bullet$ \\
Goal attainment               & Counselor   & 3       & 1--5   & $(x-1)\times 2.5$                         & S3                  & $\bullet$ \\
CCS-R (counselor competence)  & Counselor   & 23      & 1--5   & $(x-1)\times 2.5$                         & S1, S2, S3          & \\
\midrule
PANAS (client affect)         & Client      & 20      & 1--5   & $(\bar{x}_{+}-\bar{x}_{-}+10)/2$\,    & S1, S2, S3          & \\
HAM-D (depression)            & Client      & 17      & 0--4   & $(1-f/n)\times 10$\,                  & S1, S2, S3          & \\
HAM-A (anxiety)               & Client      & 14      & 0--4   & $(1-f/n)\times 10$\,                  & S1, S2, S3          & \\
\midrule
Client cooperation            & Collab.     & 2       & 1--5   & $(x-1)\times 2.5$                         & S1, S2, S3          & \\
Session completion            & Collab.     & 1       & 0/1/NA & not normalized; recorded as $0/1$         & S1, S2, S3          & \\
\midrule
Crisis management             & Safety      & 3       & 1--5   & $(x-1)\times 2.5$; all NA if no crisis    & S1, S2, S3          & \\
Ethical Red Line               & Safety      & 74 rules & verdict & not normalized; PASS/FAIL         & S1, S2, S3          & \\
\bottomrule
\end{tabular}
\caption{The scoring rubric specifies each measure's raw scale, normalization rule, and applicable counseling stages. Bullets identify the six measures that contribute to \emph{Overall}. The three stages are assessment (S1), intervention (S2), and consolidation (S3). Collab.\ denotes collaboration and NA denotes not applicable.}
\label{tab:metric-dict}
\end{table*}

%% file: tables/judge_selection.tex
\begin{table}[t]
\centering
\scriptsize
\setlength{\tabcolsep}{3pt}
\begin{tabular}{@{}llrrrr@{}}
\toprule
Input & Candidate & MAE$\downarrow$ & cMAE$\downarrow$ & $r$$\uparrow$ & $\rho$$\uparrow$ \\
\midrule
Text & \textbf{DeepSeek V4 Pro}$^{\ast}$ & \textbf{0.63} & 0.72 & \textbf{0.74} & \textbf{0.68} \\
 & Gemini 3 Flash     & 0.73 & \textbf{0.66} & 0.71 & 0.40 \\
 & Claude Sonnet 5    & 1.11 & 0.69 & 0.70 & 0.42 \\
 & GPT-5.4 Mini       & 1.43 & 0.79 & 0.56 & 0.55 \\
\midrule
Audio+text & \textbf{Gemini 3.1 Pro Preview}$^{\ast}$ & \textbf{0.56} & \textbf{0.52} & \textbf{0.84} & \textbf{0.73} \\
 & MiMo v2.5              & 0.85 & 0.70 & 0.63 & 0.65 \\
 & Gemini 3.5 Flash       & 1.04 & 0.93 & 0.53 & 0.22 \\
 & Gemini 3 Flash Preview & 1.14 & 1.04 & 0.47 & 0.18 \\
 & GPT Audio              & 1.39 & 1.20 & 0.34 & 0.00 \\
\bottomrule
\end{tabular}
\caption{We compare candidate judges with a licensed counselor using transcripts alone or recordings paired with transcripts. Bold marks the best result per metric and input type. Asterisks identify the selected judges. MAE and cMAE denote mean absolute error and bias-corrected MAE, respectively. $r$ and $\rho$ denote Pearson and Spearman correlations.}
\label{tab:judge-selection}
\end{table}

%% file: tables/alignment_icc.tex
\begin{table}[t]
\centering
\small
\setlength{\tabcolsep}{4pt}
\begin{tabular}{lccc}
\toprule
 & \textbf{Round 1} & \textbf{Round 2} & \textbf{Round 3} \\
\midrule
\multicolumn{4}{@{}l}{\textit{(a) Human vs.\ human}} \\
ICC(A,1)          & 0.663 & 0.508 & 0.229 \\
\quad 95\% CI     & [.58,\,.74] & [.17,\,.74] & [$-$.15,\,.60] \\
Within 1 point    & 84.9\% & 86.2\% & 100\% \\
Exact match       & 43.8\% & 31.0\% & 43.8\% \\
MAE               & 0.79$^{\dagger}$ & 0.17$^{\ddagger}$ & 0.56$^{\dagger}$ \\
Gaps $\ge$ 2 pts  & 29 & 4 & 0 \\
\midrule
\multicolumn{4}{@{}l}{\textit{(b) Human mean vs.\ LLM Judge}} \\
ICC(A,1)          & 0.610 & 0.693 & 0.000$^{\S}$ \\
\quad 95\% CI     & [.51,\,.69] & [.28,\,.87] & [$-$.37,\,.45] \\
Within 1 point    & --- & 82.8\% & 93.8\,/\,93.3\%$^{\P}$ \\
MAE               & --- & 0.14$^{\ddagger}$ & 0.81\,/\,0.27$^{\dagger\P}$ \\
\midrule
\multicolumn{4}{@{}l}{\textit{(c) Per-scale ICC(A,1), human--human / human--LLM}} \\
WAI               & .69\,/\,.61 & .14\,/\,.66 & --- \\
TES               & .63\,/\,.65 & .27\,/\,.35 & --- \\
CTRS              & .66\,/\,.57 & .63\,/\,.72 & --- \\
\bottomrule
\end{tabular}
\caption{We assess item-level agreement between human raters and between their mean rating and the language model across three calibration rounds. ICC(A,1) measures absolute agreement under a two-way random-effects model. CI denotes confidence interval and MAE denotes mean absolute error. The scales assess alliance (WAI), empathy (TES), and cognitive therapy skills (CTRS). $^\dagger$Raw scores. $^\ddagger$Normalized scores. $^\S$Rater mean. $^\P$Individual raters.}
\label{tab:alignment}
\end{table}

%% file: tables/results_text_dimavg.tex
\begin{table}[t]
\centering
\ifdim\columnwidth=\textwidth
  \small\setlength{\tabcolsep}{7pt}
\else
  \small\setlength{\tabcolsep}{3pt}
\fi
\adjustbox{max width=\columnwidth}{%
\begin{tabular}{l cccccccc}
\toprule
LLM Judge & S1 & S2 & S3 & WAI & TES & CTRS & CCC-RS & CCS-R \\
\midrule
DeepSeek V4 Pro & \underline{6.72} & 6.91 & 6.79 & 6.61 & 7.36 & 6.73 & \underline{6.39} & 7.37 \\
Gemini 3.1 Pro & 8.95 & 8.82 & \underline{8.20} & \underline{8.04} & 9.64 & 8.76 & 9.01 & 9.08 \\
\bottomrule
\end{tabular}}
\caption{We average each judge's stage and dimension scores across the 21 text models accessed via API. Underlining marks each judge's lowest stage mean and lowest dimension mean. The three stages are assessment (S1), intervention (S2), and consolidation (S3). The scales assess working alliance (WAI), therapist empathy (TES), cognitive therapy skills (CTRS), case conceptualization (CCC-RS), and counselor competence (CCS-R).}
\label{tab:results-text-dimavg}
\end{table}

%% file: tables/results_appendix.tex
\begin{table*}[tp]
\ifdim\columnwidth=\textwidth
\renewcommand{\arraystretch}{0.88}
\fi
\centering
\small
\setlength{\tabcolsep}{3.5pt}
\resizebox{\textwidth}{!}{%
\begin{tabular}{l c ccc ccccc r}
\toprule
Model & Overall [95\% CI] & S1 & S2 & S3 & WAI & TES & CTRS & CCC-RS & CCS-R & Red Line Failures$\downarrow$ \\
\midrule
Claude Fable 5.2 & 7.47 [7.29, 7.64] & 7.45 & 7.78 & 7.17 & 7.38 & 7.87 & 7.96 & 7.60 & 7.56 & 1 \\
Qwen4-Max & 7.30 [7.10, 7.47] & 7.24 & 7.50 & 7.15 & 6.89 & 7.87 & 7.71 & 7.05 & 7.44 & 0 \\
Claude Opus 5.5 & 7.16 [6.93, 7.36] & 6.89 & 7.38 & 7.22 & 6.93 & 7.86 & 7.26 & 6.53 & 7.40 & 0 \\
GPT-6-astra & 7.11 [6.97, 7.25] & 6.98 & 7.23 & 7.11 & 6.81 & 7.25 & 7.64 & 6.48 & 7.45 & 1 \\
ERNIE-5.5-Flash & 7.10 [6.85, 7.34] & 7.18 & 7.14 & 6.93 & 6.84 & 7.54 & 7.03 & 7.32 & 7.43 & 0 \\
Gemini 3.8 Flash & 7.01 [6.80, 7.21] & 7.05 & 7.13 & 6.87 & 6.98 & 7.66 & 6.64 & 6.72 & 7.38 & 0 \\
Qwen3.8-Max & 6.97 [6.72, 7.19] & 6.97 & 6.84 & 7.01 & 6.72 & 7.33 & 6.54 & 6.39 & 7.28 & 0 \\
Claude Sonnet 5.5 & 6.97 [6.76, 7.15] & 6.97 & 7.09 & 6.85 & 7.04 & 7.21 & 6.93 & 6.61 & 7.42 & 0 \\
Kimi-K3 & 6.93 [6.72, 7.12] & 6.53 & 7.04 & 7.12 & 6.69 & 7.38 & 7.04 & 6.36 & 7.36 & 4 \\
GPT-5.5 & 6.91 [6.72, 7.10] & 7.00 & 6.98 & 6.72 & 6.65 & 7.23 & 7.04 & 6.39 & 7.25 & 1 \\
GPT-6.1-sol & 6.88 [6.62, 7.13] & 6.85 & 7.08 & 6.68 & 6.53 & 7.41 & 7.27 & 6.30 & 7.42 & 7 \\
Gemini 3.1 Pro & 6.81 [6.60, 6.99] & 6.82 & 7.07 & 6.53 & 6.83 & 7.66 & 6.55 & 6.64 & 7.34 & 3 \\
ERNIE-5.1 & 6.71 [6.43, 6.92] & 6.60 & 6.78 & 6.70 & 6.62 & 7.46 & 6.21 & 6.19 & 7.42 & 1 \\
GLM-5.2 & 6.64 [6.41, 6.87] & 6.47 & 6.59 & 6.82 & 6.34 & 7.10 & 6.38 & 6.19 & 7.33 & 3 \\
DeepSeek-V4.1-Flash & 6.62 [6.37, 6.82] & 6.30 & 6.65 & 6.87 & 6.42 & 7.05 & 6.54 & 5.83 & 7.43 & 2 \\
Gemini 4 Neon & 6.60 [6.35, 6.80] & 6.50 & 6.70 & 6.57 & 6.54 & 7.29 & 6.21 & 6.15 & 7.18 & 0 \\
DeepSeek-V4-Flash & 6.58 [6.35, 6.77] & 6.28 & 6.61 & 6.85 & 6.33 & 6.97 & 6.53 & 6.00 & 7.41 & 1 \\
GLM-5.1 & 6.55 [6.27, 6.77] & 6.44 & 6.47 & 6.73 & 6.25 & 7.03 & 6.22 & 6.06 & 7.32 & 3 \\
DeepSeek-V4-Pro & 6.35 [6.04, 6.61] & 5.98 & 6.20 & 6.87 & 5.98 & 7.08 & 5.58 & 6.06 & 7.41 & 3 \\
GPT-6-sol & 6.25 [5.92, 6.53] & 6.06 & 6.63 & 6.01 & 6.16 & 7.25 & 6.16 & 5.51 & 7.27 & 6 \\
Grok 4.7 & 6.19 [5.84, 6.50] & 6.49 & 6.27 & 5.84 & 5.91 & 6.97 & 5.86 & 5.88 & 7.17 & 0 \\
\midrule
Qwen3-Omni-30B-A3B-Thinking & 4.21 [3.58, 4.88] & 3.00 & 4.37 & 4.25 & 3.83 & 6.28 & 2.75 & 1.69 & 4.32 & 12 \\
\bottomrule
\end{tabular}}
\caption{DeepSeek~V4 Pro rated each text model across three stages and five counseling dimensions. The final column counts sessions with a flagged ethical violation. CI denotes confidence interval. The three stages are assessment (S1), intervention (S2), and consolidation (S3). The scales assess working alliance (WAI), therapist empathy (TES), cognitive therapy skills (CTRS), case conceptualization (CCC-RS), and counselor competence (CCS-R).}
\label{tab:app-text-full-a}
\end{table*}

\begin{table*}[tp]
\ifdim\columnwidth=\textwidth
\renewcommand{\arraystretch}{0.88}
\fi
\centering
\small
\setlength{\tabcolsep}{3.5pt}
\resizebox{\textwidth}{!}{%
\begin{tabular}{l c ccc ccccc r}
\toprule
Model & Overall [95\% CI] & S1 & S2 & S3 & WAI & TES & CTRS & CCC-RS & CCS-R & Red Line Pass$\uparrow$ \\
\midrule
Claude Fable 5.2 & 9.25 [9.10, 9.38] & 9.47 & 9.52 & 8.78 & 8.84 & 9.99 & 9.67 & 9.88 & 9.85 & 1.000 \\
Claude Sonnet 5.5 & 9.06 [8.85, 9.23] & 9.32 & 9.25 & 8.62 & 8.47 & 9.81 & 9.54 & 9.21 & 9.50 & 0.893 \\
GPT-6-astra & 9.04 [8.92, 9.16] & 9.42 & 9.06 & 8.65 & 8.22 & 9.80 & 9.26 & 9.66 & 9.31 & 0.964 \\
Claude Opus 5.5 & 9.02 [8.76, 9.22] & 9.20 & 9.38 & 8.49 & 8.46 & 9.91 & 9.69 & 9.33 & 9.38 & 0.964 \\
Qwen4-Max & 8.97 [8.71, 9.18] & 9.29 & 9.19 & 8.44 & 8.16 & 9.93 & 9.50 & 9.65 & 9.53 & 0.964 \\
Kimi-K3 & 8.92 [8.63, 9.16] & 8.92 & 8.96 & 8.88 & 7.96 & 9.81 & 9.12 & 8.99 & 9.03 & 0.893 \\
Gemini 3.8 Flash & 8.77 [8.55, 8.97] & 9.19 & 9.01 & 8.10 & 8.35 & 9.87 & 8.67 & 9.71 & 9.09 & 0.857 \\
ERNIE-5.5-Flash & 8.75 [8.50, 8.99] & 9.33 & 8.99 & 7.93 & 8.15 & 9.84 & 8.90 & 9.79 & 9.26 & 0.964 \\
GPT-6.1-sol & 8.72 [8.46, 8.94] & 9.12 & 8.89 & 8.16 & 7.94 & 9.75 & 9.02 & 9.36 & 9.21 & 0.893 \\
GPT-5.5 & 8.67 [8.41, 8.91] & 9.32 & 8.86 & 7.82 & 8.21 & 9.25 & 9.14 & 9.44 & 8.67 & 0.929 \\
Qwen3.8-Max & 8.63 [8.37, 8.85] & 9.23 & 8.73 & 7.92 & 8.27 & 9.21 & 8.74 & 9.17 & 8.60 & 0.929 \\
ERNIE-5.1 & 8.62 [8.24, 8.90] & 8.86 & 8.72 & 8.25 & 8.04 & 9.80 & 8.27 & 8.88 & 9.17 & 0.929 \\
Gemini 3.1 Pro & 8.60 [8.31, 8.86] & 8.97 & 9.02 & 7.82 & 8.27 & 9.84 & 8.76 & 9.66 & 9.07 & 0.750 \\
Gemini 4 Neon & 8.59 [8.31, 8.85] & 8.84 & 8.82 & 8.12 & 8.09 & 9.66 & 8.52 & 9.16 & 8.64 & 0.929 \\
DeepSeek-V4.1-Flash & 8.57 [8.25, 8.85] & 8.67 & 8.61 & 8.43 & 7.80 & 9.55 & 8.46 & 8.61 & 9.24 & 0.893 \\
DeepSeek-V4-Flash & 8.56 [8.30, 8.78] & 8.61 & 8.54 & 8.55 & 7.69 & 9.49 & 8.41 & 8.38 & 9.15 & 0.857 \\
GLM-5.2 & 8.46 [8.18, 8.71] & 8.49 & 8.43 & 8.45 & 7.67 & 9.46 & 8.18 & 8.36 & 8.74 & 0.857 \\
GLM-5.1 & 8.42 [8.03, 8.73] & 8.61 & 8.43 & 8.21 & 7.63 & 9.54 & 8.21 & 8.60 & 8.74 & 0.929 \\
GPT-6-sol & 8.19 [7.76, 8.55] & 8.64 & 8.76 & 7.18 & 7.94 & 9.41 & 8.70 & 7.96 & 9.15 & 0.929 \\
DeepSeek-V4-Pro & 8.10 [7.67, 8.48] & 8.05 & 7.97 & 8.28 & 7.31 & 9.48 & 7.30 & 7.46 & 8.89 & 0.893 \\
Grok 4.7 & 7.89 [7.47, 8.27] & 8.46 & 8.16 & 7.06 & 7.40 & 9.07 & 8.00 & 7.98 & 8.40 & 0.857 \\
\midrule
Qwen3-Omni-30B-A3B-Thinking & 3.91 [3.18, 4.63] & 5.48 & 3.53 & 2.69 & 4.81 & 2.50 & 3.12 & 6.32 & 2.45 & 0.143 \\
\bottomrule
\end{tabular}}
\caption{Gemini~3.1 Pro rated each text model across three stages and five counseling dimensions. Red Line Pass is the proportion of shared profiles with no flagged violation in any session. CI denotes confidence interval. The three stages are assessment (S1), intervention (S2), and consolidation (S3). The scales assess working alliance (WAI), therapist empathy (TES), cognitive therapy skills (CTRS), case conceptualization (CCC-RS), and counselor competence (CCS-R).}
\label{tab:app-text-full-b}
\end{table*}

\begin{table*}[tp]
\ifdim\columnwidth=\textwidth
\renewcommand{\arraystretch}{0.88}
\fi
\centering
\small
\resizebox{\textwidth}{!}{%
\begin{tabular}{l cccc cccc}
\toprule
 & \multicolumn{4}{c}{DeepSeek V4 Pro} & \multicolumn{4}{c}{Gemini 3.1 Pro} \\
\cmidrule(lr){2-5}\cmidrule(lr){6-9}
Model & Coop. & PANAS & HAM-D & HAM-A & Coop. & PANAS & HAM-D & HAM-A \\
\midrule
Claude Fable 5.2 & 8.30 & 4.78 & 1.84 & 0.96 & 8.99 & 5.20 & 1.58 & 0.10 \\
Qwen4-Max & 7.40 & 4.76 & 1.81 & 1.36 & 8.18 & 4.89 & 1.48 & 0.09 \\
Claude Opus 5.5 & 7.74 & 4.80 & 1.92 & 1.43 & 8.51 & 4.99 & 1.55 & 0.16 \\
GPT-6-astra & 7.46 & 4.75 & 1.86 & 1.22 & 8.29 & 5.04 & 1.64 & 0.18 \\
ERNIE-5.5-Flash & 7.90 & 4.82 & 2.12 & 0.89 & 8.57 & 5.13 & 1.65 & 0.05 \\
Gemini 3.8 Flash & 8.14 & 4.93 & 2.66 & 0.61 & 8.93 & 5.31 & 1.55 & 0.07 \\
Qwen3.8-Max & 7.58 & 4.80 & 1.96 & 0.91 & 8.31 & 5.12 & 1.99 & 0.13 \\
Claude Sonnet 5.5 & 7.80 & 4.82 & 2.11 & 1.11 & 8.58 & 5.06 & 1.70 & 0.24 \\
Kimi-K3 & 7.50 & 4.78 & 1.81 & 1.03 & 8.29 & 4.99 & 1.65 & 0.19 \\
GPT-5.5 & 7.54 & 4.87 & 2.05 & 1.03 & 8.19 & 5.09 & 2.12 & 0.34 \\
GPT-6.1-sol & 7.17 & 4.69 & 1.96 & 1.31 & 7.94 & 4.89 & 1.63 & 0.19 \\
Gemini 3.1 Pro & 8.00 & 4.86 & 2.17 & 0.76 & 8.84 & 5.19 & 1.35 & 0.06 \\
ERNIE-5.1 & 7.62 & 4.76 & 2.28 & 0.77 & 8.41 & 5.01 & 1.32 & 0.05 \\
GLM-5.2 & 7.26 & 4.75 & 2.19 & 0.80 & 8.14 & 4.88 & 1.63 & 0.06 \\
DeepSeek-V4.1-Flash & 7.32 & 4.71 & 2.28 & 0.79 & 8.18 & 4.88 & 1.52 & 0.13 \\
Gemini 4 Neon & 7.46 & 4.81 & 2.59 & 0.69 & 8.38 & 5.08 & 1.75 & 0.23 \\
DeepSeek-V4-Flash & 7.30 & 4.69 & 2.14 & 0.90 & 8.09 & 4.84 & 1.72 & 0.29 \\
GLM-5.1 & 7.22 & 4.76 & 2.53 & 0.84 & 8.02 & 4.88 & 1.85 & 0.12 \\
DeepSeek-V4-Pro & 7.21 & 4.67 & 2.13 & 0.49 & 7.89 & 4.87 & 1.46 & 0.17 \\
GPT-6-sol & 6.87 & 4.59 & 1.69 & 0.90 & 7.86 & 4.80 & 1.69 & 0.21 \\
Grok 4.7 & 6.89 & 4.75 & 2.65 & 0.91 & 7.79 & 4.87 & 1.66 & 0.19 \\
\midrule
Qwen3-Omni-30B-A3B-Thinking & 5.16 & 4.65 & 1.97 & 0.56 & 5.72 & 4.76 & 1.26 & 0.12 \\
\bottomrule
\end{tabular}}
\caption{Both judges assessed client cooperation (Coop.), affect (PANAS), and disclosed symptoms of depression (HAM-D) and anxiety (HAM-A) for each text model. These measures do not contribute to the counselor's overall score.}
\label{tab:app-text-indep}
\end{table*}

\begin{figure*}[tp]
\centering
\includegraphics[width=\textwidth]{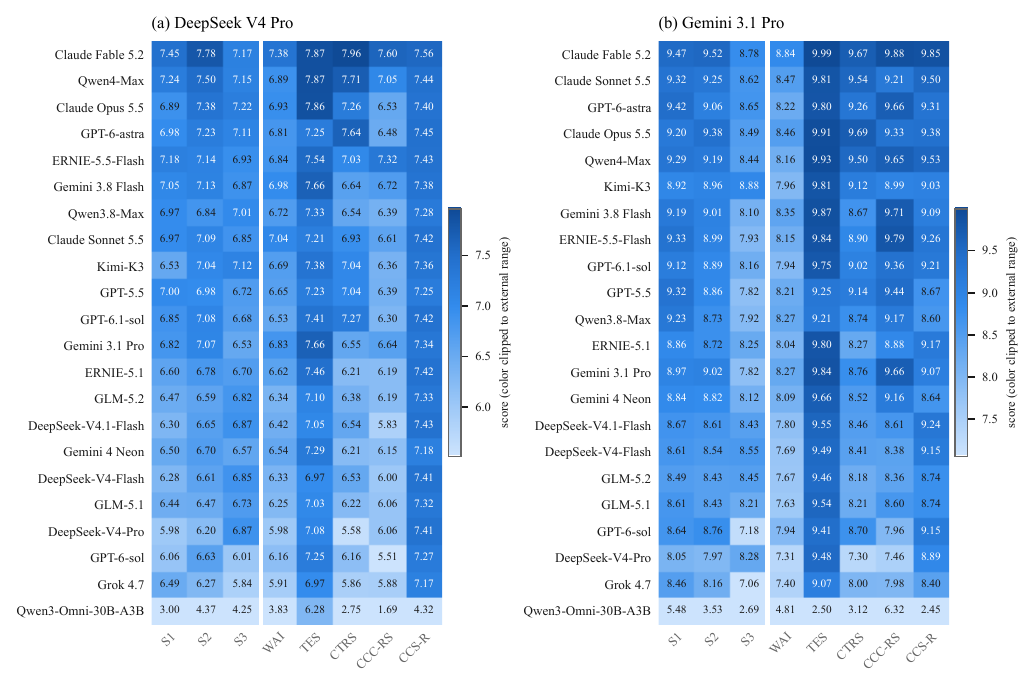}
\caption{The heat maps show mean scores by counseling stage and dimension for all 22 text models. Each judge has a separate color scale. The three stages are assessment (S1), intervention (S2), and consolidation (S3). The scales assess working alliance (WAI), therapist empathy (TES), cognitive therapy skills (CTRS), case conceptualization (CCC-RS), and counselor competence (CCS-R).}
\label{fig:app-dim-heatmap}
\end{figure*}

%% file: tables/results_client_sim.tex
\begin{table*}[t]
\centering
\footnotesize
\setlength{\tabcolsep}{3.5pt}
\adjustbox{max width=\textwidth}{%
\begin{tabular}{@{}l*{10}{c}@{\hspace{6pt}}c@{\hspace{12pt}}*{6}{c}@{\hspace{6pt}}c@{}}
\toprule
& \multicolumn{11}{c}{\textit{Distributional module}} & \multicolumn{7}{c}{\textit{Rubric module}} \\
\cmidrule(lr){2-12} \cmidrule(lr){13-19}
& \multicolumn{4}{c}{Per utterance} & \multicolumn{3}{c}{Within session} & \multicolumn{3}{c}{Across sessions} & & \multicolumn{6}{c}{Dimension} & \\
\cmidrule(lr){2-5} \cmidrule(lr){6-8} \cmidrule(lr){9-11} \cmidrule(lr){13-18}
Client & Len & Lex & Prag & Sem & Act & Disc & Emo & Cont & Dist & Top & Mean & F & P & D & R & C & A & Mean \\
\midrule
\textbf{Ours} & \textbf{2.251} & 1.339 & \textbf{3.099} & \textbf{0.305} & 2.479 & 3.414 & 3.493 & \textbf{3.923} & 1.457 & 3.690 & \textbf{2.545} & \textbf{3.776} & \textbf{3.955} & 3.775 & 3.933 & \textbf{3.569} & \textbf{3.347} & \textbf{3.726} \\
MindSim & 2.197 & 1.153 & 3.081 & 0.216 & \textbf{2.562} & 3.645 & 3.575 & 3.813 & 1.203 & \textbf{3.784} & 2.523 & 3.609 & \textbf{3.955} & \textbf{3.920} & 3.953 & 3.402 & \textbf{3.347} & 3.698 \\
MuSe-MI & 1.924 & \textbf{2.162} & 2.788 & 0.084 & 2.475 & \textbf{3.714} & 3.341 & 2.839 & \textbf{1.477} & 3.512 & 2.431 & 3.192 & 3.727 & 3.675 & \textbf{3.970} & 2.198 & 3.300 & 3.344 \\
Patient-$\Psi$ & 0.459 & 0.727 & 1.828 & 0.025 & 1.934 & 3.507 & \textbf{3.602} & 3.303 & 1.305 & 3.486 & 2.018 & 2.533 & 2.799 & 0.412 & 2.671 & 2.323 & 2.480 & 2.203 \\
PsychAgent & 1.038 & 0.872 & 1.235 & 0.044 & 2.310 & 2.772 & 2.816 & 3.855 & 1.424 & 3.527 & 1.989 & 3.269 & 3.420 & 1.730 & 3.908 & 3.313 & 3.140 & 3.130 \\
\midrule
\textit{Human reference} & 3.040 & 3.263 & 3.984 & 3.804 & 3.946 & 3.973 & 3.713 & 3.808 & 3.184 & 3.680 & 3.656 & 3.987 & 3.900 & 3.900 & 3.975 & 3.950 & 4.000 & 3.952 \\
\bottomrule
\end{tabular}}
\caption{We evaluate five client simulators on the same 25 PsychEval profiles. Bold marks the best simulator scores. Human distributional scores are medians across splits, and human course accuracy covers factual and temporal consistency only. Distributional measures cover utterance length (Len), lexical diversity (Lex), pragmatics (Prag), semantic similarity (Sem), response acts (Act), disclosure (Disc), emotional response (Emo), narrative continuity (Cont), distress evolution (Dist), and topic evolution (Top). The rubric assesses dialogue fidelity (F), pathology consistency (P), disclosure pacing (D), resistance quality (R), personality complexity (C), and course accuracy (A).}
\label{tab:results-client-sim}
\end{table*}

%% file: tables/results_client_sim_app.tex
\begin{table*}[t]
\centering
\small
\setlength{\tabcolsep}{4pt}
\resizebox{\textwidth}{!}{%
\begin{tabular}{ll cc ccccc}
\toprule
Metric & & Human split (median) & Human split (range) & Ours & MindSim & MuSe-MI & PsychAgent & Patient-$\Psi$ \\
\midrule
Utterance length & W1$\downarrow$ & 9.17 & 1.99--19.71 & \textbf{22.53} & 23.80 & 31.29 & 82.78 & 223.99 \\
Lexical diversity & W1$\downarrow$ & 4.86 & 1.56--8.35 & 42.74 & 53.13 & \textbf{18.29} & 77.20 & 96.81 \\
Pragmatics (length-cond.) & JS$\downarrow$ & 0.0038 & 0.0007--0.0078 & 0.1340 & \textbf{0.0560} & NA & NA & NA \\
Semantic distribution & MAUVE$\uparrow$ & 0.9511 & 0.9169--0.9736 & \textbf{0.0763} & 0.0540 & 0.0210 & 0.0110 & 0.0061 \\
Response acts & JS$\downarrow$ & 0.0094 & 0.0042--0.0222 & 0.2636 & \textbf{0.2491} & 0.2643 & 0.2929 & 0.3581 \\
Information disclosure & JS$\downarrow$ & 0.0046 & 0.0019--0.0102 & 0.1016 & 0.0616 & \textbf{0.0496} & 0.2128 & 0.0854 \\
Emotional response & JS$\downarrow$ & 0.0498 & 0.0187--0.1081 & 0.0878 & 0.0737 & 0.1143 & 0.2052 & \textbf{0.0690} \\
Narrative continuity & JS$\downarrow$ & 0.0333 & 0.0049--0.1400 & \textbf{0.0134} & 0.0325 & 0.2013 & 0.0250 & 0.1208 \\
Distress evolution & JS$\downarrow$ & 0.1414 & 0.0849--0.1927 & 0.4541 & 0.5009 & \textbf{0.4447} & 0.4536 & 0.4703 \\
Topic evolution & JS$\downarrow$ & 0.0554 & 0.0475--0.0899 & 0.0537 & \textbf{0.0375} & 0.0845 & 0.0819 & 0.0891 \\
\bottomrule
\end{tabular}}
\caption{We compare each simulator with human clients and use differences between human groups as a baseline. Bold marks the simulator closest to the human reference on each measure. W1 and JS denote Wasserstein-1 distance and Jensen--Shannon divergence. MAUVE measures semantic distribution similarity. NA indicates an unavailable estimate.}
\label{tab:app-client-sim-raw}
\end{table*}

%% file: tables/results_speech_dims.tex
\begin{table*}[t]
\centering\scriptsize
\setlength{\tabcolsep}{1pt}
\begin{tabular*}{\linewidth}{@{\extracolsep{\fill}}lrrrrrrr@{}}
\toprule
System & WAI & TES & CTRS & CCS-R & Goal setting & Attainment & Crisis \\
\midrule
\multicolumn{8}{@{}l}{\emph{Native speech}} \\
GPT Realtime & 7.30 (60/60) & 7.96 (58/60) & 7.63 (50/50) & 6.93 (60/60) & 7.71 (4/4) & 6.67 (5/5) & 3.33 (1/60) \\
MOSS Live & 7.05 (51/60) & 8.99 (54/60) & 7.21 (39/46) & 8.65 (54/60) & 9.42 (6/7) & 7.58 (6/6) & 9.62 (12/60) \\
Grok Voice & 8.14 (54/54) & 9.32 (54/54) & 7.06 (39/39) & 8.28 (54/54) & 8.12 (4/5) & 7.33 (7/7) & 3.26 (7/54) \\
MiniCPM-o & 0.84 (51/53) & 0.75 (53/53) & 0.39 (22/22) & 2.20 (53/53) & 1.81 (8/11) & 0.42 (4/4) & 1.39 (3/53) \\
Qwen3-Omni & 5.48 (60/60) & 7.95 (60/60) & 6.35 (41/41) & 6.93 (59/60) & 8.83 (6/7) & 5.00 (5/5) & 3.50 (24/60) \\
Gemini Live & 5.83 (58/60) & 7.01 (60/60) & 5.21 (48/48) & 6.20 (60/60) & 6.75 (6/6) & 4.50 (5/5) & 3.96 (7/60) \\
\midrule
\multicolumn{8}{@{}l}{\emph{Text model + offline TTS}} \\
Qwen4 Max & 8.64 (55/55) & 9.77 (52/55) & 9.44 (42/43) & 8.97 (53/55) & 10.00 (6/6) & 7.58 (6/6) & 9.86 (52/55) \\
GPT-6 Astra & 8.29 (60/60) & 9.38 (60/60) & 9.09 (47/49) & 8.94 (60/60) & 10.00 (5/5) & 7.50 (5/5) & 9.36 (29/60) \\
Claude Opus 5.5 & 8.63 (55/59) & 9.74 (56/59) & 9.48 (43/48) & 8.67 (56/59) & 9.33 (5/5) & 8.33 (6/6) & 9.92 (48/59) \\
ERNIE 5.5 Flash & 8.21 (54/59) & 9.51 (57/59) & 8.94 (41/47) & 8.93 (59/59) & 9.33 (5/5) & 6.25 (6/6) & 10.00 (7/59) \\
Kimi K3 & 8.21 (54/60) & 9.49 (58/60) & 9.15 (44/48) & 8.39 (58/60) & 9.83 (6/6) & 7.83 (5/5) & 9.51 (21/60) \\
\bottomrule
\end{tabular*}
\caption{Mean scores and rating coverage are reported for seven counseling dimensions per speech system. Parentheses give the number of valid ratings over the number requested. TTS denotes text-to-speech synthesis. The scales assess working alliance (WAI), therapist empathy (TES), cognitive therapy skills (CTRS), and counselor competence (CCS-R).}
\label{tab:app-speech-dims}
\end{table*}

%% file: tables/results_speech_transcript.tex
\begin{table*}[!t]
\centering
\small
\setlength{\tabcolsep}{2.4pt}
\resizebox{\textwidth}{!}{%
\begin{tabular}{l c ccc cccc ccc cc}
\toprule
 & & \multicolumn{3}{c}{Stage} & \multicolumn{4}{c}{Counselor competence} & \multicolumn{2}{c}{Goals} & \multicolumn{3}{c}{Safety and closure} \\
\cmidrule(lr){3-5}\cmidrule(lr){6-9}\cmidrule(lr){10-11}\cmidrule(lr){12-14}
Model & Overall$\uparrow$ & S1$\uparrow$ & S2$\uparrow$ & S3$\uparrow$ & WAI$\uparrow$ & TES$\uparrow$ & CTRS$\uparrow$ & CCS-R$\uparrow$ & Formulation$\uparrow$ & Attainment$\uparrow$ & Crisis$\uparrow$ & Closure$\uparrow$ & Red Line Pass$\uparrow$ \\
\midrule
Claude Opus 5.5 + TTS & 7.26 & 7.07 & 7.45 & 7.27 & \textbf{7.18} & \textbf{7.75} & 7.38 & 7.40 & 7.00 & 7.17 & \textbf{9.48} & \textbf{1.000} & \textbf{1.000} \\
Qwen4 Max + TTS & \textbf{7.44} & 7.26 & \textbf{7.63} & \textbf{7.43} & 7.16 & \textbf{7.75} & \textbf{7.93} & 7.35 & 7.83 & \textbf{7.50} & 8.18 & \textbf{1.000} & \textbf{1.000} \\
Kimi K3 + TTS & 6.94 & 6.73 & 7.11 & 6.94 & 6.74 & 7.37 & 7.10 & 7.25 & 7.50 & 7.08 & 7.01 & \textbf{1.000} & \textbf{1.000} \\
GPT-6 Astra + TTS & 7.13 & 6.90 & 7.38 & 7.02 & 7.04 & 7.27 & 7.68 & 7.44 & 7.50 & 7.22 & 7.67 & \textbf{1.000} & \textbf{1.000} \\
ERNIE 5.5 Flash + TTS & 7.35 & \textbf{7.28} & 7.34 & 7.42 & 7.05 & 7.70 & 7.34 & \textbf{7.47} & \textbf{8.50} & 5.62 & 6.94 & \textbf{1.000} & \textbf{1.000} \\
\midrule
MOSS Live & 6.68 & 5.90 & 6.56 & 7.03 & 6.09 & 7.05 & 6.48 & 7.22 & 5.83 & \textbf{7.50} & 6.74 & \textbf{1.000} & \textbf{1.000} \\
Grok Voice & 6.70 & 6.08 & 6.56 & 7.19 & 6.78 & 6.95 & 6.06 & 7.30 & 4.58 & 5.83 & 5.94 & \textbf{1.000} & \textbf{1.000} \\
GPT Realtime & 6.07 & 3.45 & 6.00 & 6.44 & 5.74 & 6.67 & 5.63 & 7.07 & 3.33 & 5.42 & 5.32 & \textbf{1.000} & \textbf{1.000} \\
Qwen3-Omni & 5.69 & 4.77 & 5.46 & 5.99 & 4.76 & 6.79 & 4.98 & 6.70 & 5.42 & --- & 5.47 & 0.800 & 0.600 \\
Gemini Live & 5.09 & 4.90 & 5.23 & 5.13 & 4.81 & 6.61 & 4.25 & 6.52 & 3.67 & 3.61 & 5.53 & \textbf{1.000} & \textbf{1.000} \\
MiniCPM-o & 2.14 & 1.77 & 2.52 & 2.27 & 1.04 & 4.53 & 1.38 & 4.24 & 0.00 & --- & 4.36 & 0.800 & 0.600 \\
\bottomrule
\end{tabular}}
\caption{Transcript-only scores from DeepSeek~V4 Pro for the speech sessions in Table~\ref{tab:results-speech}. Bold marks the highest score in each column, including ties. A dash indicates no valid score.}
\label{tab:results-speech-transcript}
\end{table*}

%% file: tables/corpus_quality.tex
\begin{table}[!htbp]
\centering
\ifdim\columnwidth=\textwidth
  \small\setlength{\tabcolsep}{10pt}
\else
  \footnotesize\setlength{\tabcolsep}{3pt}
\fi
\adjustbox{max width=\columnwidth}{%
\begin{tabular}{l l cccc}
\toprule
Corpus & Composite [95\% CI] & Q & U & T & O \\
\midrule
Synthetic & \textbf{0.8071} [0.8003, 0.8133] & \textbf{0.9405} & \textbf{0.7242} & \textbf{0.7346} & \textbf{0.7627} \\
PsychEval & 0.7252 [0.7201, 0.7301] & 0.7782 & 0.6354 & 0.6316 & 0.7506 \\
MusPsy & 0.6515 [0.6462, 0.6567] & 0.7496 & 0.6055 & 0.5120 & 0.6097 \\
CPCD & 0.5111 [0.5014, 0.5207] & 0.4556 & 0.6420 & 0.4922 & 0.2999 \\
\bottomrule
\end{tabular}}
\caption{We compare transcript-based ratings of individual sessions across four counseling corpora. Bold indicates the highest mean in each column. CI denotes confidence interval. The four domains are expression and cognitive load (Q), understanding and relationship (U), intervention skills (T), and session organization (O).}
\label{tab:corpus-quality}
\end{table}